\documentclass[11pt]{article}

\usepackage[preprint]{acl}
\usepackage{times}
\usepackage{latexsym}
\usepackage[T1]{fontenc}
\usepackage[utf8]{inputenc}
\usepackage{amsmath,amsfonts,bm}

\def\eqref#1{equation~\ref{#1}}

\def\1{\bm{1}}

\DeclareMathAlphabet{\mathsfit}{\encodingdefault}{\sfdefault}{m}{sl}
\SetMathAlphabet{\mathsfit}{bold}{\encodingdefault}{\sfdefault}{bx}{n}

\DeclareMathOperator*{\argmin}{arg\,min}

\usepackage{amsmath,amssymb,amsthm,mathtools}
\usepackage{booktabs}
\usepackage{graphicx}
\usepackage{microtype}
\usepackage{xcolor}
\usepackage{colortbl}
\usepackage{multirow}
\usepackage{array}
\usepackage{tabularx}
\usepackage{algpseudocode}
\usepackage{float}
\usepackage{placeins}
\usepackage{hyperref}
\usepackage{url}
\definecolor{darkblue}{HTML}{000099}

\newtheorem{proposition}{Proposition}
\newtheorem{corollary}{Corollary}
\newcommand{\method}{\textsc{AdaWhiten}}
\floatstyle{ruled}
\newfloat{algorithm}{tbp}{loa}
\floatname{algorithm}{Algorithm}
\algrenewcommand\algorithmicrequire{\textbf{Input:}}
\algrenewcommand\algorithmicensure{\textbf{Output:}}

\title{AdaWhiten: Adaptive Factor Selection for Low-Rank MoE Compression}

\author{
\textbf{Zihan Yang}\textsuperscript{1,2}\thanks{Work done during an internship at Intellifusion Inc.},
\textbf{Feng Lin}\textsuperscript{2}\thanks{Corresponding author.},
\textbf{Yifan Yang}\textsuperscript{2},
\textbf{Yue-Jiao Gong}\textsuperscript{1},
\\
\textbf{Yishan Yao}\textsuperscript{1,2},
\textbf{Pengyu Li}\textsuperscript{1,2},
\textbf{Xiaotian Yu}\textsuperscript{2},
\textbf{Aijun Li}\textsuperscript{2}
\\
\textsuperscript{1}South China University of Technology,
\textsuperscript{2}Intellifusion Inc.
}

\begin{document}

\maketitle

\begin{abstract}
Mixture-of-Experts (MoE) language models require substantial memory to store all expert weights. Recent methods reduce this footprint using truncated singular value decomposition (SVD) to approximate expert weights as products of smaller matrices, uniformly applying whitening to reduce reconstruction error on calibration activations. However, the benefits of whitening vary across expert projections, and lower local reconstruction error does not necessarily translate into better model performance. We introduce \method{}, a training-free plug-in that adaptively selects between unwhitened and whitened factors for existing low-rank MoE compression methods, preserving their parameter budgets, factor-sharing structures, and inference structures. It estimates changes in teacher-to-student KL using locally recomputed expert outputs, cached KL gradients, and a Fisher approximation. The resulting scores guide candidate screening and joint selection within each layer without repeated full-model evaluations. Extensive experiments on diverse MoE models demonstrate that \method{} comprehensively improves state-of-the-art low-rank compression methods in both perplexity and zero-shot accuracy, particularly at high compression ratios, while incurring low additional cost.
\end{abstract}

\section{Introduction}
\label{sec:introduction}

Mixture-of-Experts (MoE) architectures scale language models by activating only a small subset of experts for each token \citep{jiang2024mixtral,yang2024qwen2,yang2025qwen3}. Although sparse activation reduces computation, storing expert weights still requires substantial memory. Recent MoE compression methods reduce this footprint through low-rank factorization, using truncated singular value decomposition (SVD) to approximate expert weight matrices as products of smaller matrices \citep{li2025moesvd,gu2025d2moe}. These methods use calibration activations to construct whitened factors that reduce local output reconstruction error \citep{wang2025svdllm,li2025moesvd,gu2025d2moe}. Despite sophisticated decompositions and sharing structures, these methods apply whitening uniformly, leaving factor-type selection unexplored as an opportunity to improve compression quality.

\begin{figure}[!t]
\centering
\includegraphics[width=0.98\linewidth]{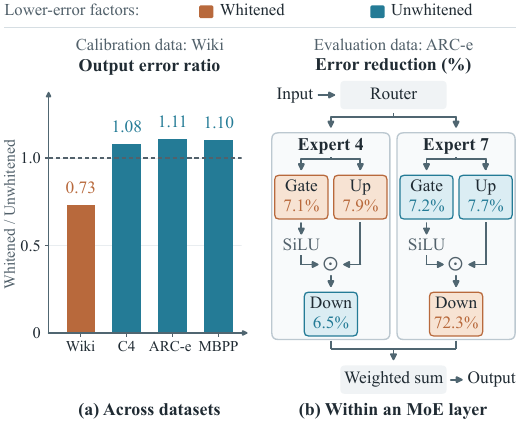}
\vspace{-5pt}
\caption{Factor preferences vary across domains and expert projections. \textbf{(a)} For the illustrated projection, Wiki-whitened factors yield lower reconstruction error on Wiki but higher error on others; values are squared error ratios (whitened/unwhitened). \textbf{(b)} Preferences differ within one layer on the same dataset; percentages indicate error reductions over the alternative factor type.}
\vspace{-10pt}
\label{fig:local-svd}
\end{figure}

Whitening's benefits vary across domains and expert projections. For the illustrated projection, Wiki-whitened factors yield lower reconstruction error on held-out Wiki but higher error on several non-Wiki datasets (Figure~\ref{fig:local-svd}(a)). Factor preferences also differ within the same layer and domain (Figure~\ref{fig:local-svd}(b)). These findings expose a limitation of uniform whitening: it overlooks useful alternatives at individual projections, motivating explicit factor selection to exploit both types within existing parameter budgets (details in Appendix~\ref{app:local-svd}).

Realizing this opportunity requires evaluating factor choices at the model level and selecting them jointly. Local reconstruction error reveals differences between candidates, while their impact on final predictions depends on expert nonlinearities, routed aggregation, subsequent layers, and interactions among choices. We therefore use KL divergence between the original and compressed models' predictive distributions on unlabeled calibration inputs as the selection objective. The challenge is to evaluate interacting choices efficiently: repeatedly running the full model for candidate configurations is costly, and the search must respect each compression method's factor-sharing constraints.

We introduce \method{}, a training-free plug-in for practical adaptive factor selection in low-rank MoE compression. It locally recomputes expert outputs to capture nonlinear changes, then uses cached KL gradients and a Fisher approximation to estimate their impact on predictions. These scores guide candidate screening and joint selection within each layer, capturing interactions without repeated full-model evaluations. Selection units follow sharing constraints, accommodating expert-specific, group-shared, and layer-shared decompositions. \method{} preserves parameter budgets, factor-sharing structures, and inference structures, improving accuracy within existing compressed architectures. Backward passes compute selection statistics without updating model parameters.

Across diverse MoE models, three state-of-the-art compression methods, and compression ratios of 20\%, 40\%, and 60\%, \method{} consistently improves average zero-shot accuracy in all 27 settings and reduces perplexity by 4.15\% on average. Accuracy gains grow with higher compression ratios, highlighting its value across sharing structures and compression budgets at low additional cost.

Our main contributions are as follows:
\begin{itemize}
\item We identify factor-type selection as an opportunity to improve MoE compression, supported by empirical and theoretical analysis of whitening's varying reconstruction benefits.
\item We propose \method{}, a training-free plug-in for efficient KL-guided joint factor selection across different sharing structures, preserving existing parameter budgets and inference structures.
\item Across MoE models, compression methods, and budgets, \method{} lowers perplexity by 4.15\% on average and consistently improves average zero-shot accuracy, demonstrating practical value of adaptive factor selection at low additional cost.
\end{itemize}

\begin{figure*}[!t]
\centering
\includegraphics[width=0.95\linewidth]{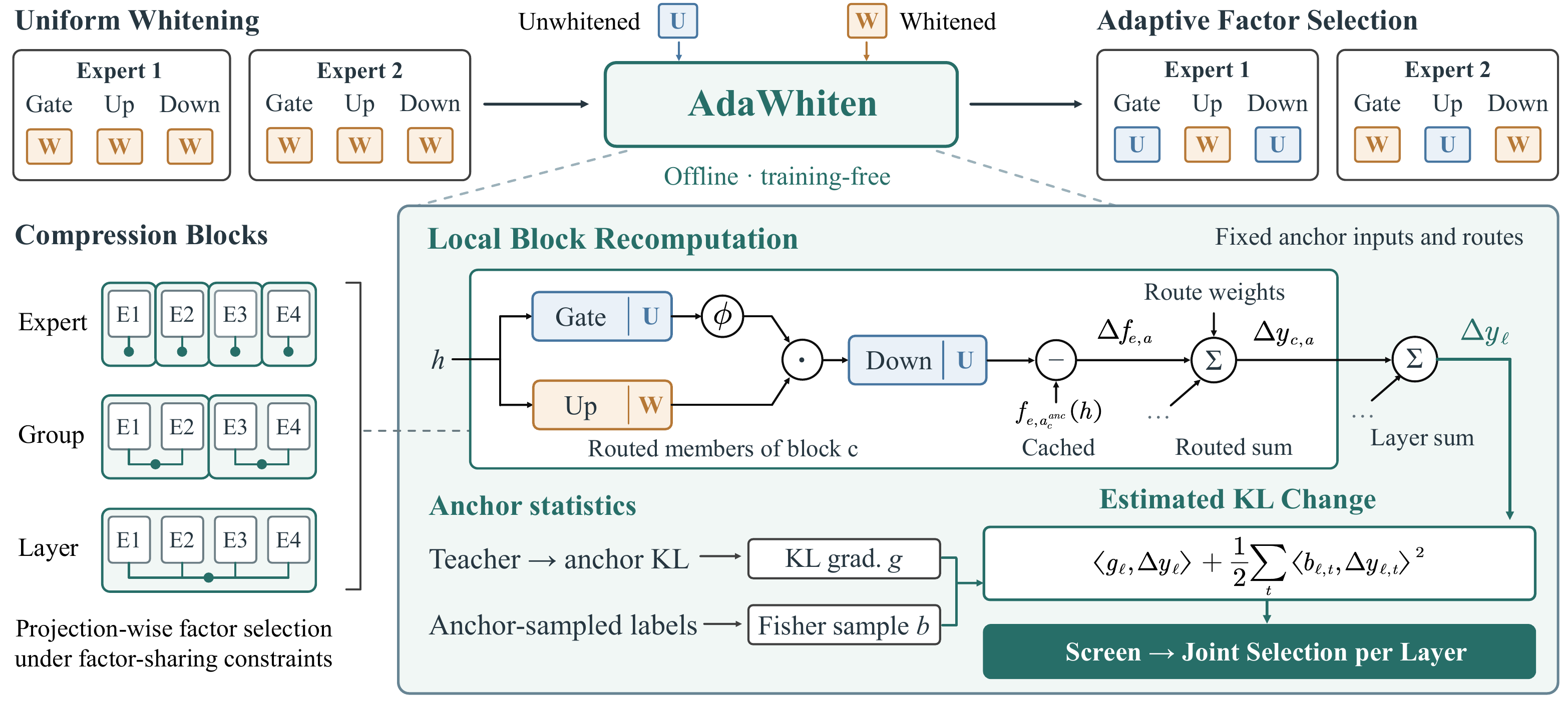}
\vspace{-2pt}
\caption{\method{} plugs into low-rank MoE compression between candidate construction and model assembly. Compression blocks follow factor-sharing constraints at expert, group, or layer granularity. Cached KL gradients, Fisher estimates, and local output changes support candidate screening and joint selection of gate, up, and down factors within each layer. Ranks, factor-sharing structures, and inference structures are preserved.}
\vspace{-5pt}
\label{fig:selection-mechanism}
\end{figure*}

\section{Motivation}
\label{sec:problem}

\subsection{Why Adaptive Factor Selection?}
\label{sec:low-rank-background}

We first consider a single projection matrix $W$ with rank budget $r$, without additional regularization or factor-sharing constraints. Given calibration inputs $X_{\mathrm{cal}}$, unwhitened and whitened SVD solve
\begin{equation}
\begin{aligned}
\widehat W^{\mathrm U}&\in\argmin_{\operatorname{rank}(\widetilde W)\le r}
\|W-\widetilde W\|_F^2,\\
\widehat W^{\mathrm W}&\in\argmin_{\operatorname{rank}(\widetilde W)\le r}
\|(W-\widetilde W)X_{\mathrm{cal}}\|_F^2,
\end{aligned}
\label{eq:factor-objectives}
\end{equation}
respectively \citep{mirsky1960symmetric,wang2025svdllm}.

Whitening optimizes reconstruction on calibration inputs, but deployment input statistics are unknown. We therefore examine how the two approximations behave under uncertainty in these statistics. Let $X_{\mathrm{cal}}$ contain $N$ input vectors as columns, with second moment $C_{\mathrm{cal}}=X_{\mathrm{cal}}X_{\mathrm{cal}}^\top/N$. For deployment inputs $x$, consider $C=\mathbb E[xx^\top]\succeq0$ satisfying $\|C-C_{\mathrm{cal}}\|_*\le\eta$, where $\eta\ge0$ is the uncertainty radius. For a fixed candidate $k\in\{\mathrm U,\mathrm W\}$ with $\Delta W^k=\widehat W^k-W$, the worst-case expected squared output error over this uncertainty set is
\begin{equation}
\mathcal R^k(\eta)
=\frac1N\|\Delta W^kX_{\mathrm{cal}}\|_F^2
+\eta\|\Delta W^k\|_2^2,
\label{eq:robust-reconstruction}
\end{equation}
where $\|\cdot\|_*$ and $\|\cdot\|_2$ denote nuclear and spectral norms. The two terms separate calibration error from its largest increase under input uncertainty (proofs in Appendix~\ref{app:factor-rationale}).

Whitened SVD minimizes the calibration term, while the unwhitened minimizes the spectral term, controlling how quickly the worst-case error grows with $\eta$. If unwhitened factors have strictly smaller spectral error, they achieve lower worst-case error beyond a finite radius. The crossover depends on projection-specific calibration and spectral error gaps, so different projections can favor different factor types at the same radius, motivating retaining both candidates (empirical support in Table~\ref{tab:selection-strategies}).

\subsection{Preserving Predictive Behavior}
\label{sec:behavior-motivation}

Building on the local reconstruction analysis above, we evaluate combinations of the two factor types by how well they preserve the model's predictive behavior. Local reconstruction measures the fidelity of individual projections, while final predictions reflect how their outputs interact through expert nonlinearities, routed aggregation, and subsequent layers. These predictions provide a model-level criterion for joint factor selection. We therefore use KL divergence from the original model's predictive distributions to the compressed model's on the same calibration inputs \citep{tseng2025yaqa}. This captures probability changes across the vocabulary beyond the most likely token, using the original model as a reference without task-specific labels.

\section{Methodology}
\label{sec:method}

\method{} selects unwhitened or whitened factors at fixed parameter budgets and sharing structures. We define the selection space and objective, then present KL estimation, and layer-wise joint selection. An overview is shown in Figure~\ref{fig:selection-mechanism}.

\subsection{Selection Space and Objective}
\label{sec:selection-objective}

\paragraph{Compression blocks.}
\label{sec:compression-structures}
We partition the experts within each layer into disjoint \emph{compression blocks} according to the underlying factor-sharing constraints. Each block uses one factor type per projection, keeping coupled factors together. Common block granularities include individual experts, expert groups, and all experts in a layer \citep{gu2025d2moe,li2025moesvd,xu2026tdmoe}.

\paragraph{Candidate factors.}
For each projection type within a block, we construct unwhitened and input-whitened candidates using the underlying compression method. Both retain the same ranks and factor-sharing structure, preserving the parameter budget. Appendix~\ref{app:compressor-integration} details their construction.

\paragraph{Selection objective.}
For each block $c$, an action $a_c\in\mathcal A_c\subseteq\{\mathrm U,\mathrm W\}^3$ specifies the factor types for the gate, up, and down projections, respectively. The set $\mathcal A_c$ contains combinations compatible with the compression structure. Actions across all blocks define a model configuration $\mathbf a=(a_c)_c$. We seek a configuration minimizing teacher-to-student KL on $n$ unlabeled calibration sequences:
\begin{equation}
\mathcal L(\mathbf a)
=\frac1n\sum_{i=1}^n\frac1{T_i}\sum_{u=1}^{T_i}
D_{\mathrm{KL}}(p_{i,u}^{0}\,\Vert\,p_{i,u}^{\mathbf a}),
\label{eq:source-objective}
\end{equation}
where $p_{i,u}^{0}$ and $p_{i,u}^{\mathbf a}$ are the next-token distributions of the original (teacher) and compressed models given the same prefix $x_{i,<u}$. Here, $T_i$ is the number of prediction positions in sequence $i$, and $\mathcal L^{(i)}(\mathbf a)$ denotes its mean KL over these positions. The objective weights all sequences equally.

\subsection{Estimating KL Changes}
\label{sec:curvature-correction}

To avoid full-model evaluation for each candidate, we instead estimate KL changes around a fixed \emph{anchor} $\mathbf a^{\mathrm{anc}}$: the uniform unwhitened or whitened configuration with lower calibration KL. Cached anchor inputs, routing decisions, KL gradients, and Fisher statistics enable efficient scoring of locally recomputed output changes.

\paragraph{Local output changes.}
\label{sec:block-approximation}
For expert $e$, the gate, up, and down projection matrices determine its output:
\begin{equation}
f_e(h)=W_{\mathrm d}[\phi(W_{\mathrm g}h)\odot(W_{\mathrm u}h)],
\label{eq:expert-map}
\end{equation}
where $\phi$ is the activation function and $\odot$ denotes elementwise multiplication. For each block configuration $a$, we recompute the complete expert output at the anchor inputs. This retains how changes in the gate and up projections interact through activation and multiplication before the down projection. Unlike weight-space linearization, it captures nonlinear activation changes and interactions among replaced projections (see Appendix~\ref{app:output-remainder}).

Let $\Delta f_{e,a}=f_{e,a}-f_{e,a_c^{\mathrm{anc}}}$ denote expert $e$'s output change when block $c$ switches from its anchor action to $a$. Anchor inputs and routing remain fixed, so output changes arise solely from factor replacement. The block's contribution to the layer output change is
\begin{equation}
\Delta y_{c,a,t}^{(i)}
=\sum_{e\in c\cap\mathcal R_{\ell,t}^{(i)}}
r_{\ell,e,t}^{(i)}\Delta f_{e,a}(h_{\ell,t}^{(i)}),
\label{eq:local-output-change}
\end{equation}
where $h_{\ell,t}^{(i)}$, $r_{\ell,e,t}^{(i)}$, and $\mathcal R_{\ell,t}^{(i)}$ are the anchor input, routing weight, and selected expert set for token $t$ in layer $\ell$ of sequence $i$. Only experts in block $c$ selected by the anchor router contribute; if none are selected for a token, the block contributes zero. We concatenate these token-wise changes into $\Delta y_{c,a}^{(i)}$.

For the disjoint blocks $\mathcal C_\ell$ in layer $\ell$, a layer configuration $\mathbf a_\ell=(a_c)_{c\in\mathcal C_\ell}$ produces
\begin{equation}
\Delta y_\ell^{(i)}(\mathbf a_\ell)
=\sum_{c\in\mathcal C_\ell}\Delta y_{c,a_c}^{(i)}.
\label{eq:layer-output-change}
\end{equation}
Thus, nonlinear changes within experts are preserved by local recomputation, while contributions across blocks add at the layer output. This output change is exact at the fixed anchor inputs and routes; its effect on the model's predictive distributions is approximated next.

\paragraph{Second-order KL approximation.}
Let $\Delta\mathcal L_\ell^{(i)}$ denote the KL change induced by replacing only the anchor's layer-$\ell$ output $y_\ell^{(i)}$ with $y_\ell^{(i)}+\Delta y_\ell^{(i)}$. A second-order Taylor expansion at the anchor gives
\begin{equation}
\Delta\mathcal L_\ell^{(i)}
\approx\langle g_\ell^{(i)},\Delta y_\ell^{(i)}\rangle
+\tfrac12\Delta y_\ell^{(i)\top}H_\ell^{(i)}\Delta y_\ell^{(i)},
\label{eq:layer-kl-taylor}
\end{equation}
where $g_\ell^{(i)}=\nabla_{y_\ell^{(i)}}\mathcal L^{(i)}$ and $H_\ell^{(i)}$ are the teacher-KL gradient and Hessian at the anchor. The gradient is generally nonzero because the compressed anchor differs from the teacher. The quadratic term captures curvature and interactions between block output changes \citep{molchanov2019importance}. To avoid computing the full Hessian, we approximate it with the model Fisher $F_\ell^{(i)}$ in MoE output space \citep{martens2020natural}, estimated through sampled gradients without constructing the matrix.

At each prediction position $u$, we independently sample $\widetilde v_{i,u}\sim p_{i,u}^{\mathrm{anc}}$ while keeping input prefixes fixed. Backpropagating their normalized log probabilities gives
\begin{equation}
b_\ell^{(i)}=\frac1{\sqrt{T_i}}\sum_{u=1}^{T_i}
\nabla_{y_\ell^{(i)}}\log p_{i,u}^{\mathrm{anc}}(\widetilde v_{i,u}).
\label{eq:fisher-gradient}
\end{equation}
For a fixed input, $\mathbb E[b_\ell^{(i)}b_\ell^{(i)\top}]=F_\ell^{(i)}$, with expectation over sampled tokens. The factor $1/\sqrt{T_i}$ ensures that the expected outer product matches the curvature scaling of the token-averaged KL objective. The gradient $g_\ell^{(i)}$ determines the first-order term, while $b_\ell^{(i)}$ supplies the curvature estimate for the second-order term.

To simplify curvature estimation, we retain only token-wise diagonal Fisher blocks, estimated by $b_{\ell,t}^{(i)}b_{\ell,t}^{(i)\top}$. This omits cross-token curvature but preserves interactions among compression blocks contributing to the same token. Here, each $b_{\ell,t}^{(i)}$ aggregates gradients from affected predictions, yielding squared-inner-product curvature terms:
\begin{equation}
J_\ell^{(i)}(\mathbf a_\ell)
=\langle g_\ell^{(i)},\Delta y_\ell^{(i)}\rangle
+\tfrac12\!\sum_t\!
\langle b_{\ell,t}^{(i)},\Delta y_{\ell,t}^{(i)}\rangle^2.
\label{eq:tbf-sequence-score}
\end{equation}
Averaging over calibration sequences gives the estimated layer-wise KL change:
\begin{equation}
\bar J_\ell(\mathbf a_\ell)
=\frac1n\sum_{i=1}^{n}J_\ell^{(i)}(\mathbf a_\ell).
\label{eq:layer-objective}
\end{equation}
Negative scores predict lower KL than the anchor. With $g$ and $b$ cached, candidate scoring requires only local output recomputation and inner products. These scores guide filtering and joint selection in Section~\ref{sec:configuration-selection} (derivation in Appendix~\ref{app:tbf-construction}).

\subsection{Efficient Joint Selection}
\label{sec:configuration-selection}

\paragraph{Configuration filtering.}
With all other blocks fixed at the anchor, configuration $a$ of block $c$ has per-sequence and mean scores
\begin{equation}
\begin{aligned}
j_{c,a}^{(i)}
&=J_\ell^{(i)}(a,\mathbf a_{\ell,-c}^{\mathrm{anc}}),\\
\bar j_{c,a}
&=\frac1n\sum_{i=1}^{n}j_{c,a}^{(i)}.
\end{aligned}
\label{eq:block-score-definition}
\end{equation}
To account for sampling uncertainty, we require $\bar j_{c,a}<-\lambda\mathrm{SE}_{c,a}$, where $\mathrm{SE}_{c,a}$ is the standard error across calibration sequences and $\lambda=1$ by default.

To mitigate Taylor approximation error, we also screen by relative output-change magnitude:
\begin{equation}
\delta_{c,a}=\sqrt{
\frac{\sum_i\|\Delta y_{c,a}^{(i)}\|_2^2}
     {\sum_i\|y_\ell^{(i)}\|_2^2}}.
\label{eq:relative-perturbation}
\end{equation}
Let $Q_\rho(\delta)$ be the empirical $\rho$-quantile over non-anchor configurations across the model, with default $\rho=0.95$. Candidates meeting the criteria:
\begin{equation}
\mathcal A_c^{\mathrm f}
=\{a\in\mathcal A_c:
\bar j_{c,a}<-\lambda\mathrm{SE}_{c,a},\
\delta_{c,a}\le Q_\rho(\delta)\}.
\label{eq:reliable-actions}
\end{equation}
The anchor is retained as a fallback and the starting point for search:
\begin{equation}
\mathcal A_c^{\mathrm{adm}}
=\mathcal A_c^{\mathrm f}\cup\{a_c^{\mathrm{anc}}\}.
\label{eq:admissible-configurations}
\end{equation}

\paragraph{Joint selection.}
We approximate the overall KL change by summing layer scores, omitting cross-layer interactions. In each layer, quadratic interactions make each block's preferred configuration depend on other choices, motivating joint selection. Expanding the layer score gives
\begin{equation}
\bar J_\ell(\mathbf a_\ell)
=\sum_{c\in\mathcal C_\ell}\bar j_{c,a_c}
+\sum_{\substack{c,d\in\mathcal C_\ell\\c<d}}
K_{cd}(a_c,a_d),
\label{eq:joint-objective-expanded}
\end{equation}
where $\bar j_{c,a_c}$ scores each block's change alone, and
\begin{equation}
K_{cd}(a,a')
=\frac1n\sum_{i,t}
\langle b_{\ell,t}^{(i)},\Delta y_{c,a,t}^{(i)}\rangle
\langle b_{\ell,t}^{(i)},\Delta y_{d,a',t}^{(i)}\rangle
\label{eq:pairwise-coefficients}
\end{equation}
captures interactions between block changes: positive values raise their combined score, while negative values lower it.

Starting from the anchor, coordinate descent updates one block at a time in a fixed order. For block $c$, other blocks remain at their current configurations $\widehat{\mathbf a}_{\ell,-c}$:
\begin{equation}
a_c^\star\in\argmin_{a\in\mathcal A_c^{\mathrm{adm}}}
\bar J_\ell(a,\widehat{\mathbf a}_{\ell,-c}).
\label{eq:coordinate-update}
\end{equation}
An update is accepted only if it strictly decreases the layer score. Each sweep visits all blocks; search stops when a full sweep makes no changes or after 20 sweeps. Single-block layers select the lowest-scoring admissible configuration.

Cached block scores and pairwise terms reduce each update to scalar arithmetic without additional model evaluations. The selected factors across layers form the final compressed model. Appendix~\ref{app:joint-objective} provides the derivation, and Algorithm~\ref{alg:adaptive} summarizes the procedure.

\section{Experiments}
\label{sec:experiments}

\begin{table*}[!t]
\centering
{\fontsize{7}{7}\selectfont
\setlength{\tabcolsep}{2pt}\renewcommand{\arraystretch}{1.0}
\def\DetailedMainBody{
\toprule
\multicolumn{2}{c}{} & \multicolumn{4}{c}{PPL $\downarrow$} & \multicolumn{8}{c}{Accuracy (\%) $\uparrow$} \\
\cmidrule(lr){3-6}\cmidrule(lr){7-14}
Ratio & Method & Wiki. & PTB & C4 & Avg. & Openb. & ARC-e & WinoG. & HellaS. & ARC-c & PIQA & MathQA & Avg. \\
\midrule
\multicolumn{14}{c}{\textbf{Qwen3-30B-A3B}} \\
\addlinespace[1pt]
\cellcolor{white} & D$^2$-MoE & 10.55 & 19.18 & 18.90 & 15.64 & 32.40 & 75.76 & 70.32 & 50.70 & 46.08 & 75.24 & 47.47 & 56.85 \\
\rowcolor{black!5}\cellcolor{white} & + AdaWhiten & 10.15 & 18.39 & 18.32 & \textbf{15.06} & 31.80 & 77.48 & 69.77 & 51.17 & 48.81 & 75.57 & 48.74 & \textbf{57.62} \\
\cellcolor{white} & MoE-SVD & 11.78 & 20.71 & 20.76 & 17.17 & 32.80 & 77.61 & 68.43 & 53.55 & 47.87 & 77.48 & 40.13 & 56.84 \\
\rowcolor{black!5}\cellcolor{white} & + AdaWhiten & 11.55 & 19.86 & 20.44 & \textbf{16.74} & 32.40 & 77.82 & 69.22 & 53.79 & 49.23 & 77.58 & 41.41 & \textbf{57.35} \\
\cellcolor{white} & TD-MoE & 15.64 & 26.41 & 23.76 & 21.41 & 25.20 & 77.31 & 61.96 & 51.68 & 48.81 & 76.28 & 41.54 & 54.68 \\
\rowcolor{black!5}\cellcolor{white}\multirow{-6}{*}{20\%} & + AdaWhiten & 13.91 & 24.70 & 21.89 & \textbf{19.59} & 27.40 & 77.95 & 62.43 & 51.73 & 49.23 & 76.93 & 42.75 & \textbf{55.49} \\
\noalign{\vskip0.3pt}\cline{1-14}\noalign{\vskip1pt}
\cellcolor{white} & D$^2$-MoE & 13.11 & 25.98 & 27.41 & 21.06 & 27.80 & 72.35 & 67.09 & 42.14 & 40.44 & 70.02 & 35.61 & 50.78 \\
\rowcolor{black!5}\cellcolor{white} & + AdaWhiten & 12.63 & 24.54 & 25.89 & \textbf{20.02} & 27.80 & 75.55 & 67.72 & 43.45 & 44.71 & 71.16 & 38.32 & \textbf{52.67} \\
\cellcolor{white} & MoE-SVD & 15.21 & 25.73 & 25.74 & 21.60 & 25.00 & 68.81 & 63.14 & 45.02 & 36.26 & 72.42 & 29.28 & 48.56 \\
\rowcolor{black!5}\cellcolor{white} & + AdaWhiten & 14.74 & 24.94 & 25.11 & \textbf{20.98} & 25.60 & 69.36 & 64.17 & 45.52 & 37.12 & 72.03 & 29.88 & \textbf{49.10} \\
\cellcolor{white} & TD-MoE & 32.25 & 41.62 & 38.61 & 37.28 & 19.80 & 66.92 & 55.01 & 40.66 & 32.08 & 71.38 & 27.74 & 44.80 \\
\rowcolor{black!5}\cellcolor{white}\multirow{-6}{*}{40\%} & + AdaWhiten & 26.55 & 35.70 & 33.58 & \textbf{31.69} & 20.40 & 68.43 & 56.91 & 41.88 & 35.07 & 72.14 & 29.41 & \textbf{46.32} \\
\noalign{\vskip0.3pt}\cline{1-14}\noalign{\vskip1pt}
\cellcolor{white} & D$^2$-MoE & 20.41 & 46.06 & 53.16 & 36.84 & 21.60 & 54.76 & 60.69 & 32.95 & 26.62 & 62.13 & 26.10 & 40.69 \\
\rowcolor{black!5}\cellcolor{white} & + AdaWhiten & 21.02 & 44.05 & 48.73 & \textbf{35.60} & 23.20 & 59.76 & 59.59 & 34.71 & 32.25 & 63.06 & 27.87 & \textbf{42.92} \\
\cellcolor{white} & MoE-SVD & 28.12 & 42.82 & 47.07 & 38.41 & 19.60 & 54.97 & 57.54 & 35.93 & 25.68 & 65.72 & 23.42 & 40.41 \\
\rowcolor{black!5}\cellcolor{white} & + AdaWhiten & 24.99 & 37.71 & 42.61 & \textbf{34.24} & 22.00 & 57.91 & 58.56 & 37.08 & 26.79 & 65.89 & 23.25 & \textbf{41.64} \\
\cellcolor{white} & TD-MoE & 83.45 & 75.45 & 91.42 & 83.18 & 16.80 & 48.36 & 51.22 & 32.87 & 22.27 & 63.98 & 22.24 & 36.82 \\
\rowcolor{black!5}\cellcolor{white}\multirow{-6}{*}{60\%} & + AdaWhiten & 71.30 & 69.76 & 81.26 & \textbf{73.94} & 17.00 & 48.27 & 51.14 & 33.22 & 22.95 & 63.93 & 22.61 & \textbf{37.02} \\
\midrule
\multicolumn{14}{c}{\textbf{Mixtral-8$\times$7B}} \\
\addlinespace[1pt]
\cellcolor{white} & D$^2$-MoE & 4.81 & 17.56 & 8.56 & 8.98 & 32.40 & 80.01 & 72.93 & 59.65 & 48.98 & 79.49 & 37.32 & 58.68 \\
\rowcolor{black!5}\cellcolor{white} & + AdaWhiten & 4.85 & 17.20 & 8.52 & \textbf{8.92} & 31.20 & 79.80 & 74.51 & 60.12 & 49.06 & 80.41 & 37.69 & \textbf{58.97} \\
\cellcolor{white} & MoE-SVD & 5.36 & 20.88 & 8.99 & 10.02 & 27.80 & 78.83 & 72.45 & 55.97 & 47.78 & 78.45 & 36.72 & 56.86 \\
\rowcolor{black!5}\cellcolor{white} & + AdaWhiten & 5.38 & 20.93 & 8.89 & \textbf{10.00} & 28.40 & 78.58 & 73.64 & 56.33 & 47.18 & 79.11 & 36.88 & \textbf{57.16} \\
\cellcolor{white} & TD-MoE & 5.20 & 19.71 & 8.58 & 9.58 & 31.80 & 80.09 & 75.30 & 59.06 & 49.91 & 78.84 & 37.99 & 59.00 \\
\rowcolor{black!5}\cellcolor{white}\multirow{-6}{*}{20\%} & + AdaWhiten & 5.21 & 19.78 & 8.53 & \textbf{9.58} & 32.20 & 79.97 & 74.59 & 59.16 & 50.34 & 79.33 & 37.52 & \textbf{59.01} \\
\noalign{\vskip0.3pt}\cline{1-14}\noalign{\vskip1pt}
\cellcolor{white} & D$^2$-MoE & 5.53 & 20.36 & 9.86 & 10.35 & 31.20 & 75.97 & 73.09 & 55.41 & 44.11 & 76.71 & 33.74 & 55.75 \\
\rowcolor{black!5}\cellcolor{white} & + AdaWhiten & 5.59 & 20.45 & 9.71 & \textbf{10.35} & 30.60 & 76.89 & 73.32 & 56.49 & 45.99 & 77.69 & 33.74 & \textbf{56.39} \\
\cellcolor{white} & MoE-SVD & 6.99 & 30.01 & 12.57 & 13.81 & 24.60 & 70.24 & 69.93 & 44.48 & 38.91 & 73.45 & 29.85 & 50.21 \\
\rowcolor{black!5}\cellcolor{white} & + AdaWhiten & 7.09 & 32.05 & 11.38 & \textbf{13.72} & 24.80 & 69.44 & 70.48 & 49.24 & 37.71 & 74.54 & 29.41 & \textbf{50.80} \\
\cellcolor{white} & TD-MoE & 6.27 & 25.87 & 10.28 & 11.86 & 27.20 & 73.27 & 72.77 & 53.14 & 43.60 & 75.24 & 32.83 & 54.01 \\
\rowcolor{black!5}\cellcolor{white}\multirow{-6}{*}{40\%} & + AdaWhiten & 6.27 & 25.46 & 10.11 & \textbf{11.73} & 27.20 & 73.65 & 72.61 & 54.13 & 43.94 & 76.28 & 32.33 & \textbf{54.31} \\
\noalign{\vskip0.3pt}\cline{1-14}\noalign{\vskip1pt}
\cellcolor{white} & D$^2$-MoE & 7.16 & 29.83 & 13.01 & 14.06 & 26.00 & 67.93 & 69.53 & 48.41 & 36.01 & 72.31 & 29.55 & 49.96 \\
\rowcolor{black!5}\cellcolor{white} & + AdaWhiten & 7.04 & 27.14 & 12.06 & \textbf{13.21} & 25.60 & 70.66 & 70.48 & 51.27 & 38.31 & 73.72 & 30.55 & \textbf{51.52} \\
\cellcolor{white} & MoE-SVD & 14.71 & 120.47 & 44.69 & 42.95 & 18.60 & 51.14 & 57.70 & 32.67 & 23.04 & 63.00 & 23.48 & 38.52 \\
\rowcolor{black!5}\cellcolor{white} & + AdaWhiten & 17.54 & 100.39 & 30.16 & \textbf{37.59} & 18.80 & 50.51 & 56.91 & 34.70 & 22.95 & 63.49 & 23.82 & \textbf{38.74} \\
\cellcolor{white} & TD-MoE & 9.18 & 58.39 & 20.82 & 22.35 & 22.60 & 63.34 & 64.64 & 40.45 & 31.23 & 68.06 & 26.47 & 45.26 \\
\rowcolor{black!5}\cellcolor{white}\multirow{-6}{*}{60\%} & + AdaWhiten & 9.55 & 47.59 & 15.76 & \textbf{19.28} & 23.80 & 63.26 & 66.38 & 44.61 & 32.08 & 69.64 & 26.57 & \textbf{46.62} \\
\midrule
\multicolumn{14}{c}{\textbf{Qwen2-57B-A14B}} \\
\addlinespace[1pt]
\cellcolor{white} & D$^2$-MoE & 6.29 & 9.76 & 10.21 & 8.56 & 31.40 & 77.40 & 75.30 & 60.14 & 46.50 & 79.92 & 40.54 & 58.74 \\
\rowcolor{black!5}\cellcolor{white} & + AdaWhiten & 6.31 & 9.77 & 10.16 & \textbf{8.55} & 31.00 & 77.86 & 75.69 & 60.58 & 47.78 & 79.98 & 40.40 & \textbf{59.04} \\
\cellcolor{white} & MoE-SVD & 6.63 & 10.17 & 10.10 & 8.80 & 32.40 & 77.40 & 71.11 & 59.27 & 48.21 & 79.76 & 39.56 & 58.25 \\
\rowcolor{black!5}\cellcolor{white} & + AdaWhiten & 6.61 & 10.17 & 10.09 & \textbf{8.79} & 32.20 & 77.06 & 71.74 & 59.28 & 48.38 & 80.09 & 39.70 & \textbf{58.35} \\
\cellcolor{white} & TD-MoE & 6.66 & 10.27 & 10.28 & 8.89 & 30.80 & 76.14 & 72.38 & 58.54 & 47.35 & 79.71 & 38.59 & 57.64 \\
\rowcolor{black!5}\cellcolor{white}\multirow{-6}{*}{20\%} & + AdaWhiten & 6.53 & 10.15 & 10.08 & \textbf{8.74} & 31.40 & 77.40 & 72.61 & 59.31 & 47.35 & 79.71 & 37.05 & \textbf{57.83} \\
\noalign{\vskip0.3pt}\cline{1-14}\noalign{\vskip1pt}
\cellcolor{white} & D$^2$-MoE & 6.75 & 10.53 & 11.90 & 9.46 & 30.40 & 76.89 & 76.87 & 56.69 & 46.93 & 78.45 & 38.73 & 57.85 \\
\rowcolor{black!5}\cellcolor{white} & + AdaWhiten & 6.78 & 10.52 & 11.79 & \textbf{9.44} & 32.40 & 78.32 & 76.72 & 56.92 & 48.04 & 78.78 & 39.06 & \textbf{58.61} \\
\cellcolor{white} & MoE-SVD & 7.93 & 12.03 & 12.83 & 10.70 & 29.40 & 75.08 & 69.14 & 54.21 & 45.99 & 77.53 & 34.57 & 55.13 \\
\rowcolor{black!5}\cellcolor{white} & + AdaWhiten & 7.90 & 12.00 & 12.79 & \textbf{10.66} & 30.60 & 75.34 & 69.22 & 54.38 & 45.48 & 77.26 & 35.24 & \textbf{55.36} \\
\cellcolor{white} & TD-MoE & 8.04 & 12.43 & 13.32 & 11.00 & 30.60 & 75.46 & 69.93 & 53.44 & 45.65 & 77.80 & 34.27 & 55.31 \\
\rowcolor{black!5}\cellcolor{white}\multirow{-6}{*}{40\%} & + AdaWhiten & 7.80 & 12.05 & 12.82 & \textbf{10.64} & 30.40 & 75.51 & 70.56 & 54.60 & 44.54 & 78.45 & 36.05 & \textbf{55.73} \\
\noalign{\vskip0.3pt}\cline{1-14}\noalign{\vskip1pt}
\cellcolor{white} & D$^2$-MoE & 8.28 & 14.60 & 16.66 & 12.63 & 29.80 & 73.40 & 75.30 & 49.62 & 44.88 & 74.81 & 34.07 & 54.55 \\
\rowcolor{black!5}\cellcolor{white} & + AdaWhiten & 8.31 & 14.46 & 16.49 & \textbf{12.56} & 29.40 & 75.00 & 75.61 & 49.73 & 45.90 & 74.70 & 34.84 & \textbf{55.03} \\
\cellcolor{white} & MoE-SVD & 11.12 & 17.57 & 19.05 & 15.50 & 26.20 & 70.62 & 68.03 & 45.89 & 42.15 & 74.65 & 30.45 & 51.14 \\
\rowcolor{black!5}\cellcolor{white} & + AdaWhiten & 10.81 & 17.09 & 18.36 & \textbf{15.03} & 26.60 & 71.46 & 68.35 & 46.75 & 42.24 & 75.57 & 30.99 & \textbf{51.71} \\
\cellcolor{white} & TD-MoE & 12.28 & 19.91 & 20.79 & 17.19 & 27.60 & 72.43 & 68.67 & 44.33 & 42.32 & 73.99 & 29.72 & 51.29 \\
\rowcolor{black!5}\cellcolor{white}\multirow{-6}{*}{60\%} & + AdaWhiten & 11.64 & 18.76 & 19.87 & \textbf{16.31} & 28.60 & 73.86 & 69.06 & 45.51 & 43.77 & 75.63 & 31.06 & \textbf{52.50} \\
\bottomrule
} % DetailedMainBody
\setbox0=\hbox{\begin{tabular}{c|l<{\hspace{8pt}}|*{3}{c}c<{\hspace{4pt}}|*{8}{c}}\DetailedMainBody\end{tabular}}
\setlength{\tabcolsep}{\dimexpr\tabcolsep+(\linewidth-\wd0)/28\relax}
\begin{tabular}{c|l<{\hspace{8pt}}|*{3}{c}c<{\hspace{4pt}}|*{8}{c}}\DetailedMainBody\end{tabular}}
\vspace{-5pt}
\caption{Perplexity and zero-shot accuracy across models and compression ratios. Avg. PPL is the geometric mean over three language modeling datasets; Avg. Acc. is the arithmetic mean over seven downstream tasks. Shaded rows add AdaWhiten to the whitened baselines; bold marks the best averages in each pair.}
\vspace{-5pt}
\label{tab:main-results}
\end{table*}

\subsection{Experimental Setup}
\label{sec:setup}

\paragraph{Models and compression methods.}
We evaluate \method{} on Mixtral-8$\times$7B, Qwen2-57B-A14B, and Qwen3-30B-A3B using three state-of-the-art low-rank MoE compression methods: D$^2$-MoE with expert-specific residual factors \citep{gu2025d2moe}, MoE-SVD with group-shared factors \citep{li2025moesvd}, and TD-MoE with layer-wise Tucker decomposition \citep{xu2026tdmoe}.

\paragraph{Evaluation.}
We report perplexity on WikiText-2 \citep{merity2017pointer}, PTB \citep{marcus1993building}, and C4 \citep{raffel2020exploring}. Using LM Evaluation Harness \citep{gao2023framework}, we evaluate zero-shot accuracy on seven downstream tasks: OpenBookQA \citep{mihaylov2018openbookqa}, ARC-Easy and ARC-Challenge \citep{clark2018arc}, WinoGrande \citep{sakaguchi2019winogrande}, HellaSwag \citep{zellers2019hellaswag}, PIQA \citep{bisk2020piqa}, and MathQA \citep{amini2019mathqa}. Evaluation inputs are separate from factor-selection data; detailed protocols are given in Appendix~\ref{app:component-protocol}.

\paragraph{Implementation details.}
We construct candidate factors from Wiki calibration data using the official implementations of the three compression methods. Unwhitened and Whitened apply their respective factor types uniformly, while \method{} selects between the same candidates. We evaluate nominal compression ratios of 20\%, 40\%, and 60\% under each method's budget convention. All three configurations share ranks, compressed layers, and parameter counts in each setting. Appendix~\ref{app:compressor-integration} provides candidate construction and budget details. Factor selection uses 32 sequences of 256 tokens from the WikiText-103 training set \citep{merity2017pointer}, with a predefined seed for data sampling and Fisher estimation.

\subsection{Performance Comparison}

\begin{figure}[!tb]
\centering
\includegraphics[width=0.97\columnwidth]{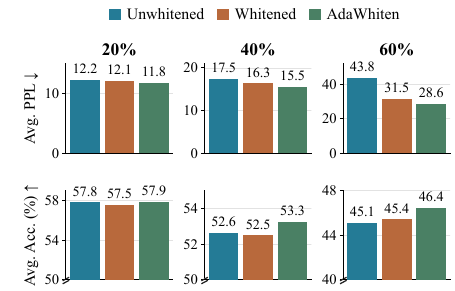}
\vspace{-5pt}
\caption{Performance across three compression ratios.}
\vspace{-5pt}
\label{fig:compression-ppl}
\end{figure}

Across three models, three compression methods, and three compression ratios, \method{} improves average accuracy over the baselines in all 27 settings, with a mean relative reduction of 4.15\% in PPL at unchanged parameter budgets (Table~\ref{tab:main-results}). The average accuracy gain increases from 0.36 at 20\% compression to 1.01 at 60\%, with the same trend holding for each compression method. The gain reaches 2.23 on Qwen3 with D$^2$-MoE at 60\% compression, highlighting \method{}'s benefits under tighter budgets. Figure~\ref{fig:compression-ppl} summarizes performance at each compression ratio, averaged across models and methods, showing lower PPL and higher accuracy than both uniform baselines. Detailed results are provided in Appendix~\ref{app:full-results}.

\subsection{Cross-domain Evaluation}

\begin{table*}[!tp]
\centering
{\fontsize{8}{8}\selectfont
\setlength{\tabcolsep}{2.5pt}\renewcommand{\arraystretch}{1.0}
\def\ArrTableBody{
\toprule
\multirow{2}{*}{Strategy} & \multicolumn{4}{c|}{D$^2$-MoE} & \multicolumn{4}{c|}{MoE-SVD} & \multicolumn{4}{c}{TD-MoE} \\
\cmidrule(lr{2pt}){2-5}\cmidrule(lr{2pt}){6-9}\cmidrule(lr{2pt}){10-13}
 & Wiki & 7MC & MBPP & Avg. & Wiki & 7MC & MBPP & Avg. & Wiki & 7MC & MBPP & Avg. \\
\midrule
Unwhitened & 1.2384 & 1.0109 & 1.0745 & 1.1079 & 0.9179 & 0.8870 & \textbf{0.8703} & 0.8918 & 1.6493 & 1.1894 & \textbf{1.8237} & \textbf{1.5541} \\
Whitened & \textbf{0.5778} & 0.9719 & 0.7130 & 0.7542 & 0.7905 & 0.8909 & 0.8937 & 0.8584 & 1.8094 & 1.4371 & 2.1250 & 1.7905 \\
\rowcolor{black!5}AdaWhiten & 0.5785 & \textbf{0.9099} & \textbf{0.6964} & \textbf{0.7283} & \textbf{0.7572} & \textbf{0.8514} & 0.8769 & \textbf{0.8285} & \textbf{1.6067} & \textbf{1.1849} & 1.9266 & 1.5727 \\
\bottomrule
} % ArrTableBody
\setbox0=\hbox{\begin{tabular}{l|cccc|cccc|cccc}\ArrTableBody\end{tabular}}
\setlength{\tabcolsep}{\dimexpr\tabcolsep+(\linewidth-\wd0)/26\relax}
\begin{tabular}{l|cccc|cccc|cccc}\ArrTableBody\end{tabular}}
\vspace{-5pt}
\caption{Cross-domain teacher KL on Qwen3 at 40\% compression ($\downarrow$). Wiki/MBPP use vocabulary KL; 7MC averages answer-choice KL over seven tasks. Avg. equally weights the three domains; bold marks column minima.}
\vspace{-5pt}
\label{tab:frozen-kl}
\end{table*}

We evaluate Wiki-selected Qwen3 configurations at 40\% compression on independent Wiki text, seven multiple-choice tasks (7MC), and MBPP reference code \citep{austin2021mbpp}. We compute teacher KL over vocabulary distributions for Wiki/MBPP and answer choices for 7MC, using identical evaluation samples across configurations (Appendix~\ref{app:cross-domain-protocol}). As shown in Table~\ref{tab:frozen-kl}, \method{} outperforms both uniform baselines in mean 7MC KL and consistently reduces MBPP KL relative to Whitened. These results demonstrate its improved prediction preservation on question and code inputs without domain-specific calibration or factor reselection. Per-task results are provided in Appendix~\ref{app:mechanism}.

\subsection{Ablation Studies}

\subsubsection{Selection Objectives and Strategies}
Table~\ref{tab:selection-strategies} compares reconstruction- and KL-guided factor selection. Adaptive minimizes layer-wise MoE-output reconstruction error over factor combinations (Appendix~\ref{app:selection-baselines}), reducing mean PPL across compression methods to 25.64 versus 28.31 for Unwhitened and 26.65 for Whitened. This supports adaptive selection under a reconstruction objective. \method{} further lowers mean PPL to 24.23 and outperforms Adaptive for every compression method, supporting our KL-guided approach. It also outperforms Projection-tied across all three methods. This variant uses the same layer-joint KL score but assigns one factor type to all projections within each block, so the comparison supports allowing projection-specific choices.

\subsubsection{KL Scoring Components}
We examine the roles of expert nonlinearities and downstream curvature in KL estimation. Under identical screening conditions, the \emph{w/o EO} replaces exact local output recomputation with a first-order approximation in the weight changes, used in both score terms. The \emph{w/o SO} retains exact local output changes but uses only the first-order KL term. Table~\ref{tab:scoring-ablation} reports measured calibration KL and the absolute difference between predicted and measured mean KL for each variant's selected configuration (Appendix~\ref{app:scoring-ablation-protocol}). Across all three methods, \method{} achieves the lowest values for both metrics. Removing either component worsens both, with larger estimation errors when curvature is omitted. These results support combining both components for accurate KL estimation and effective factor selection.

\begin{table}[!tb]
\centering
{\fontsize{8}{8}\selectfont
\setlength{\tabcolsep}{2pt}\renewcommand{\arraystretch}{1.0}
\def\ArrTableBody{
\toprule
Objective & Strategy & D$^2$-MoE & MoE-SVD & TD-MoE & Avg. \\
\midrule
\multirow{3}{*}{Recon.} & Unwhitened & 29.01 & 23.39 & 32.51 & 28.31 \\
 & Whitened & 21.06 & 21.60 & 37.28 & 26.65 \\
 & Adaptive & 21.18 & 21.58 & 34.16 & 25.64 \\
\midrule
\multirow{2}{*}{KL} & Projection-tied & 20.56 & 21.25 & 32.40 & 24.74 \\
 & \cellcolor{black!5}AdaWhiten & \cellcolor{black!5}\textbf{20.02} & \cellcolor{black!5}\textbf{20.98} & \cellcolor{black!5}\textbf{31.69} & \cellcolor{black!5}\textbf{24.23} \\
\bottomrule
} % ArrTableBody
\setbox0=\hbox{\begin{tabular}{ll|ccc|c}\ArrTableBody\end{tabular}}
\setlength{\tabcolsep}{\dimexpr\tabcolsep+(\linewidth-\wd0)/12\relax}
\begin{tabular}{ll|ccc|c}\ArrTableBody\end{tabular}}
\vspace{-5pt}
\caption{Selection strategies on Qwen3 at 40\% compression. PPL ($\downarrow$) averages geometrically over three corpora; Avg. averages arithmetically across methods. Recon. uses weight/projection-output/MoE-output errors for Unwhitened/Whitened/Adaptive.}
\vspace{-5pt}
\label{tab:selection-strategies}
\end{table}

\subsection{Factor Selection Patterns}

\begin{figure}[!tb]
\centering
\includegraphics[width=0.98\columnwidth]{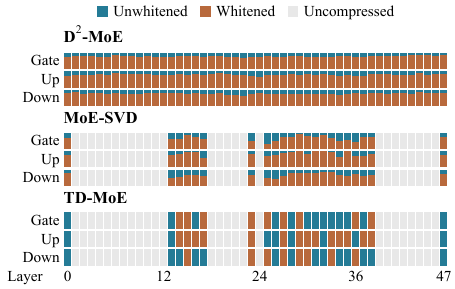}
\vspace{-5pt}
\caption{Factor choices on Qwen3 at 40\% compression. Each cell represents one projection type in one layer. Blue/orange heights indicate the fractions of blocks choosing unwhitened/whitened factors; grey marks uncompressed layers.}
\vspace{-5pt}
\label{fig:factor-patterns}
\end{figure}

Figure~\ref{fig:factor-patterns} shows \method{}'s factor choices on Qwen3 at 40\% compression. D$^2$-MoE and MoE-SVD allow choices to vary across blocks within a layer, while TD-MoE uses one choice per layer and projection. Uncompressed layers follow each method's design. These patterns illustrate adaptive factor selection under different sharing constraints.

\subsection{Efficiency}

Table~\ref{tab:selection-cost-comparison} compares compression and factor-selection times on Qwen3 at 40\% compression using two NVIDIA A100 GPUs. \method{} requires only 4.7-6.1 minutes for selection, averaging approximately 10.0\% of the base compression time. By comparison, even a single pass over the candidate pool using exact KL is estimated to cost 1.7-40.3$\times$ the base compression time. This efficiency makes adaptive factor selection practical: \method{} reuses anchor gradients for local candidate scoring and cached interaction terms for joint search, avoiding repeated full-model evaluations. The timing protocol and stage breakdown are provided in Appendix~\ref{app:offline-cost-protocol}.

\subsection{Robustness Analysis}

\paragraph{Scoring budget and screening.}
We evaluate sensitivity to the scoring budget and confidence coefficient using Qwen3 at 40\% compression. Increasing the budget from 32 to 128 sequences lowers PPL by only up to 1.4\%. Varying $\lambda\in\{0.5,1,2\}$ changes PPL by at most about 1.2\% from $\lambda=1$, showing limited sensitivity near the default. On Qwen2 at 60\% compression, varying $\rho$ yields slight, method-dependent changes in PPL and accuracy; we use 0.95 as a common default. Full sweeps appear in Appendix~\ref{app:sensitivity-results}.

\paragraph{Scoring data and seed stability.}
With Wiki-constructed factors fixed, selection using either Wiki or C4 improves PPL and accuracy over both uniform baselines across all three methods, supporting different data sources for factor construction and scoring (Appendix~\ref{app:calibration-source}). Gains persist across three Wiki-scoring runs with jointly varied data-sampling and Fisher seeds; accuracy sample standard deviations are 0.13--0.17 percentage points (Appendix~\ref{app:seed-stability}).

\begin{table}[!tb]
\centering
{\fontsize{8}{8}\selectfont
\setlength{\tabcolsep}{2pt}\renewcommand{\arraystretch}{1.0}
\def\ArrTableBody{
\toprule
\multirow{2}{*}{Strategy} & \multicolumn{2}{c|}{D$^2$-MoE} & \multicolumn{2}{c|}{MoE-SVD} & \multicolumn{2}{c}{TD-MoE} \\
\cmidrule(lr{2pt}){2-3}\cmidrule(lr{2pt}){4-5}\cmidrule(lr{2pt}){6-7}
 & KL & Error & KL & Error & KL & Error \\
\midrule
\rowcolor{black!5}AdaWhiten & 0.5543 & 0.0849 & 0.8549 & 0.0233 & 1.7999 & 0.0069 \\
w/o EO & 0.5807 & 0.1819 & 0.8615 & 0.0342 & 1.8017 & 0.0261 \\
w/o SO & 0.6645 & 0.4642 & 0.8596 & 0.0798 & 1.8009 & 0.0342 \\
\bottomrule
} % ArrTableBody
\setbox0=\hbox{\begin{tabular}{l|cc|cc|cc}\ArrTableBody\end{tabular}}
\setlength{\tabcolsep}{\dimexpr\tabcolsep+(\linewidth-\wd0)/14\relax}
\begin{tabular}{l|cc|cc|cc}\ArrTableBody\end{tabular}}
\vspace{-5pt}
\caption{KL scoring ablations on Qwen3 at 40\% compression, evaluated on each variant's selected configuration. EO/SO denote exact local output changes/the second-order term. Error is the absolute gap between predicted and measured mean KL.}
\vspace{-0pt}
\label{tab:scoring-ablation}
\end{table}

\begin{table}[!tb]
\centering
{\fontsize{8}{9}\selectfont
\setlength{\tabcolsep}{2pt}\renewcommand{\arraystretch}{1.0}
\def\ArrTableBody{
\toprule
Time (min) & D$^2$-MoE & MoE-SVD & TD-MoE \\
\midrule
Base compression & 293.09 & 54.46 & 24.83 \\
Exact KL evaluation$^\dagger$ & 11,805.56 & 663.45 & 41.53 \\
AdaWhiten selection & 6.06 & 4.71 & 4.78 \\
\bottomrule
} % ArrTableBody
\setbox0=\hbox{\begin{tabular}{l|ccc}\ArrTableBody\end{tabular}}
\setlength{\tabcolsep}{\dimexpr\tabcolsep+(\linewidth-\wd0)/8\relax}
\begin{tabular}{l|ccc}\ArrTableBody\end{tabular}}
\vspace{-5pt}
\caption{Runtime comparison. $^\dagger$ denotes the estimated exact-KL evaluation time for all non-anchor candidates, each tested once with other blocks fixed at the anchor.}
\vspace{-5pt}
\label{tab:selection-cost-comparison}
\end{table}

\section{Related Work}
\label{sec:related}

\paragraph{MoE compression.}
D$^2$-MoE, MoE-SVD, and TD-MoE exploit expert redundancy through structured low-rank decompositions \citep{gu2025d2moe,li2025moesvd,xu2026tdmoe}. Concurrent SPARE uses routing entropy to allocate expert-pruning budgets across layers \citep{yang2026spare}. Whereas SPARE adapts pruning allocation, \method{} is a plug-in for selecting low-rank factor types under fixed parameter budgets and sharing structures.

\paragraph{Fisher-based compression.}
FWSVD and GFWSVD use Fisher-weighted factorization \citep{hsu2022fwsvd,chekalina2025gfwsvd}. BRECQ and YAQA use curvature for quantization \citep{li2021brecq,tseng2025yaqa}, while IO-SVD derives KL-based input-output whitening \citep{abbasi2026iosvd}. \method{} combines KL gradients, Fisher curvature, and local output recomputation for joint factor selection.

\paragraph{Factorization and rank selection.}
ASVD and SVD-LLM use activation scaling and whitening for factor construction \citep{yuan2023asvd,wang2025svdllm}. ARS and SVD-LLM V2 adapt rank allocations \citep{gao2024ars,wang2025svdllmv2}, while ZS-SVD selects singular components using first-order loss estimates \citep{abbasi2026zssvd}. \method{} selects factor types at fixed ranks.

\paragraph{Calibration dependence.}
Swift-SVD studies calibration sources \citep{qi2026swiftsvd}, while NSVD combines activation-aware and unwhitened residual approximations within each matrix \citep{lu2025nsvd}. \method{} instead selects factor types across expert projections using teacher KL.

\section{Conclusion}

We presented \method{}, a training-free plug-in for adaptive factor selection in low-rank MoE compression. Motivated by variation in whitening's reconstruction benefits across projections and domains, it combines local output recomputation with KL gradients and Fisher curvature to guide efficient joint selection. Across three MoE models and three compression methods, \method{} improves perplexity on average and average zero-shot accuracy in all 27 settings relative to uniform whitening, with low additional cost. These findings establish adaptive factor selection as a practical way to improve the quality--memory trade-off of MoE compression, enabling existing methods to preserve more model capability within the same parameter budget.

\section*{Limitations}
\label{sec:limitations}

\paragraph{Candidate space.}
\method{} selects between two factor types at fixed ranks and sharing structures, limiting gains to the available candidates. Joint factor-type and rank optimization remains unexplored.

\paragraph{Approximation and search.}
The fixed-anchor KL approximation omits cross-layer interactions; changes in inputs and routing may reduce its accuracy. Screening can exclude jointly beneficial candidates, and coordinate descent guarantees neither global optimality nor lower measured KL.

\paragraph{Calibration dependence.}
Wiki/C4 and seed experiments show stable gains in the tested setting, but broader distribution shifts remain unverified. 

\FloatBarrier
\bibliography{references}
\appendix
\clearpage
\makeatletter
\setlength{\@fptop}{0pt}
\setlength{\@dblfptop}{0pt}
\setlength{\@fpsep}{16pt}
\setlength{\@dblfpsep}{16pt}
\makeatother
\raggedbottom
\setlength{\intextsep}{10pt plus 2pt minus 2pt}
\setcounter{dbltopnumber}{3}
\renewcommand{\dbltopfraction}{0.82}
\setlength{\dbltextfloatsep}{8pt plus 2pt minus 2pt}

\section{Local Reconstruction Analysis}
\label{app:factor-rationale}

\subsection{Calibration reconstruction and input uncertainty}

Consider a fixed linear projection $W\in\mathbb R^{m\times d}$ and a rank budget $r<\operatorname{rank}(W)$. For factor type $k\in\{\mathrm U,\mathrm W\}$, let $\widehat W^k$ be the corresponding approximation with rank at most $r$ and $\Delta W^k=\widehat W^k-W$ its weight error. On an input activation $x\in\mathbb R^d$, the output error is $\Delta W^k x$.

Let $X_{\mathrm{cal}}\in\mathbb R^{d\times N}$ contain $N$ calibration inputs as columns, with empirical second moment $C_{\mathrm{cal}}=X_{\mathrm{cal}}X_{\mathrm{cal}}^\top/N$. Deployment inputs may have a different second moment $C=\mathbb E[xx^\top]$. We model this uncertainty using a set of second moments around $C_{\mathrm{cal}}$ \citep{delage2010distributionally}:
\begin{equation}
\mathcal U_\eta
=\{C\succeq0:\|C-C_{\mathrm{cal}}\|_*\le\eta\},
\label{eq:input-moment-set}
\end{equation}
where $\eta\ge0$ is the uncertainty radius and $\|\cdot\|_*$ denotes the nuclear norm. At $\eta=0$, the input second moment matches the calibration second moment; larger radii allow larger deviations.

\begin{proposition}[Worst-case local reconstruction]
\label{prop:robust-reconstruction}
For a fixed candidate $k$, the largest expected squared output error over input distributions with second moment in $\mathcal U_\eta$ is
\begin{equation}
\begin{aligned}
\mathcal R^k(\eta)
&=\max_{C\in\mathcal U_\eta}
\operatorname{tr}((\Delta W^k)^\top\Delta W^k C)\\
&=\frac1N\|\Delta W^kX_{\mathrm{cal}}\|_F^2
+\eta\|\Delta W^k\|_2^2.
\end{aligned}
\label{eq:robust-reconstruction-proof}
\end{equation}
\end{proposition}
The first term is the reconstruction error on the calibration inputs. The second is the largest possible increase allowed by the input uncertainty set.

\begin{proof}
Fix $k$ and write $\Delta W=\Delta W^k$ and $A=(\Delta W)^\top\Delta W\succeq0$.

\emph{Expected error.} The squared output error is a quadratic form in the input, giving
\begin{equation}
\mathbb E\|\Delta W x\|_2^2
=\mathbb E[x^\top A x]
=\operatorname{tr}(AC).
\label{eq:reconstruction-moment-decomposition}
\end{equation}
Here, $x^\top A x=\operatorname{tr}(Axx^\top)$, and taking expectation inside the trace gives the last equality. Thus, for fixed $\Delta W$, input distributions with the same second moment $C$ have the same expected squared output error. For the calibration inputs, the same identity gives $\operatorname{tr}(AC_{\mathrm{cal}})=\|\Delta W X_{\mathrm{cal}}\|_F^2/N$.

\emph{Upper bound.} Write $\Delta C=C-C_{\mathrm{cal}}$. By linearity of the trace, the change from the calibration error is $\operatorname{tr}(A\Delta C)$. For any $C\in\mathcal U_\eta$, nuclear/spectral norm duality gives
\begin{equation}
\operatorname{tr}(A\Delta C)
\le\|A\|_2\|\Delta C\|_*
\le\eta\|\Delta W\|_2^2.
\label{eq:reconstruction-dual-bound}
\end{equation}
The second inequality uses $\|\Delta C\|_*\le\eta$ and $\|A\|_2=\|\Delta W\|_2^2$. Adding this bound to the calibration term yields the claimed upper bound.

\emph{Attainment.} Let $v$ be a unit leading right singular vector of $\Delta W$ and choose $C^*=C_{\mathrm{cal}}+\eta vv^\top$. Since $vv^\top\succeq0$ and $\|vv^\top\|_*=1$, we have $C^*\succeq0$ and $\|C^*-C_{\mathrm{cal}}\|_*=\eta$, so $C^*\in\mathcal U_\eta$. Its additional error is
\begin{equation}
\operatorname{tr}[A(C^*-C_{\mathrm{cal}})]
=\eta v^\top Av
=\eta\|\Delta W\|_2^2.
\label{eq:reconstruction-bound-attainment}
\end{equation}
The last equality follows from the choice of $v$. A zero-mean Gaussian with covariance $C^*$ realizes this second moment, including a degenerate Gaussian when $C^*$ is singular. Hence, an input distribution attains the upper bound.
\end{proof}

\paragraph{Whitened factors.} Whitened SVD minimizes the calibration term in Equation~\ref{eq:robust-reconstruction-proof}. To see this, let $B=C_{\mathrm{cal}}^{1/2}$. Since $BB^\top=C_{\mathrm{cal}}$, any approximation $\widetilde W$ satisfies
\begin{equation}
\frac1N\|(W-\widetilde W)X_{\mathrm{cal}}\|_F^2
=\|(W-\widetilde W)B\|_F^2.
\label{eq:whitened-calibration-norm}
\end{equation}
Let $(M)_r$ denote a truncated SVD of $M$ with rank at most $r$. Whenever $\operatorname{rank}(\widetilde W)\le r$, the product $\widetilde WB$ also has rank at most $r$. The Eckart--Young--Mirsky theorem therefore gives \citep{eckart1936approximation,mirsky1960symmetric}
\begin{equation}
\|(W-\widetilde W)B\|_F^2
\ge\|WB-(WB)_r\|_F^2.
\label{eq:whitened-calibration-bound}
\end{equation}
To attain this bound, choose $\widehat W^{\mathrm W}=(WB)_rB^\dagger$, where $\dagger$ denotes the Moore--Penrose pseudoinverse. This approximation has rank at most $r$. Moreover, $B^\dagger B$ is the orthogonal projector onto the range of $B$. The row space of $WB$, and hence that of $(WB)_r$, lies in this range, so
\begin{equation}
\widehat W^{\mathrm W}B
=(WB)_rB^\dagger B
=(WB)_r.
\label{eq:whitened-bound-attainment}
\end{equation}
Thus, the whitened approximation attains the minimum calibration error, even when $C_{\mathrm{cal}}$ is singular.

\paragraph{Unwhitened factors.} Unwhitened SVD chooses $\widehat W^{\mathrm U}=(W)_r$. By the spectral-norm form of the same theorem,
\begin{equation}
\begin{aligned}
\|\Delta W^{\mathrm U}\|_2^2
&=\min_{\operatorname{rank}(\widetilde W)\le r}
\|W-\widetilde W\|_2^2\\
&=\sigma_{r+1}(W)^2,
\end{aligned}
\label{eq:unwhitened-spectral-optimum}
\end{equation}
where $\sigma_{r+1}(W)$ is the $(r+1)$-th largest singular value of $W$. Thus, unwhitened SVD minimizes the coefficient of $\eta$ in the worst-case error. The two constructions separately minimize the calibration error and its largest possible increase per unit of input uncertainty.

\subsection{Projection-dependent factor preferences}
\label{app:mixed-risk}

For each projection $W_j$, fix an integer rank budget $0\le r_j<\operatorname{rank}(W_j)$ and a calibration matrix $X_j$ containing $N_j\ge1$ input vectors as columns. For $k\in\{\mathrm U,\mathrm W\}$, let $\widehat W_j^k$ be the corresponding SVD candidate from Equation~\ref{eq:factor-objectives}, and write $\Delta W_j^k=\widehat W_j^k-W_j$. The candidates remain fixed as $\eta$ varies. Let $\mathcal R_j^k(\eta)$ denote the worst-case expected squared output error in Proposition~\ref{prop:robust-reconstruction}, applied to $W_j$ and $X_j$ at radius $\eta\ge0$.

Define the calibration and spectral error gaps as
\begin{equation}
\begin{aligned}
\Delta_{\mathrm{cal},j}
&=\frac{\|\Delta W_j^{\mathrm U}X_j\|_F^2
-\|\Delta W_j^{\mathrm W}X_j\|_F^2}{N_j},\\
\Delta_{\mathrm{spec},j}
&=\|\Delta W_j^{\mathrm W}\|_2^2-\|\Delta W_j^{\mathrm U}\|_2^2.
\end{aligned}
\label{eq:projection-error-gaps}
\end{equation}
Whitened SVD minimizes the calibration error, so $\Delta_{\mathrm{cal},j}\ge0$. Unwhitened SVD minimizes the spectral error, so $\Delta_{\mathrm{spec},j}\ge0$. By Proposition~\ref{prop:robust-reconstruction}, the difference between their worst-case errors is
\begin{equation}
\mathcal R_j^{\mathrm W}(\eta)-\mathcal R_j^{\mathrm U}(\eta)
=-\Delta_{\mathrm{cal},j}+\eta\Delta_{\mathrm{spec},j}.
\label{eq:projection-risk-gap}
\end{equation}
When $\Delta_{\mathrm{spec},j}>0$, define the finite threshold $\eta_{\star,j}=\Delta_{\mathrm{cal},j}/\Delta_{\mathrm{spec},j}\ge0$. The difference in Equation~\ref{eq:projection-risk-gap} then equals $\Delta_{\mathrm{spec},j}(\eta-\eta_{\star,j})$.

For $0\le\eta<\eta_{\star,j}$, the whitened candidate has strictly smaller worst-case error. At $\eta=\eta_{\star,j}$, the errors are equal. For $\eta>\eta_{\star,j}$, the unwhitened candidate has strictly smaller worst-case error.

\begin{corollary}[Projection-dependent preferences]
\label{cor:projection-preferences}
Let $j\ne j'$ be two projections with $\Delta_{\mathrm{spec},j}>0$ and $\Delta_{\mathrm{spec},j'}>0$. Suppose $\eta_{\star,j}<\eta_{\star,j'}$. For every common radius $\eta_{\star,j}<\eta<\eta_{\star,j'}$, the unwhitened candidate has strictly smaller worst-case expected squared output error at $j$, and the whitened candidate has strictly smaller error at $j'$.
\end{corollary}

\begin{proof}
The assumed interval gives $\eta-\eta_{\star,j}>0$ and $\eta-\eta_{\star,j'}<0$. Since both spectral error gaps are positive, Equation~\ref{eq:projection-risk-gap} gives $\mathcal R_j^{\mathrm U}(\eta)<\mathcal R_j^{\mathrm W}(\eta)$ and $\mathcal R_{j'}^{\mathrm W}(\eta)<\mathcal R_{j'}^{\mathrm U}(\eta)$, as claimed.
\end{proof}

\paragraph{Boundary cases.} If $\Delta_{\mathrm{spec},j}=0$, the difference in Equation~\ref{eq:projection-risk-gap} equals $-\Delta_{\mathrm{cal},j}$ for every $\eta\ge0$. When $\Delta_{\mathrm{cal},j}>0$, the whitened candidate has strictly smaller error at every radius. When $\Delta_{\mathrm{cal},j}=0$, the errors are equal at every radius.

If $\Delta_{\mathrm{cal},j}=0<\Delta_{\mathrm{spec},j}$, then $\eta_{\star,j}=0$. The errors are equal at $\eta=0$, and the unwhitened candidate has strictly smaller error for every $\eta>0$.

\section{Integration with MoE Compressors}
\label{app:compressor-integration}

\subsection{Candidate construction}

We construct unwhitened and input-whitened candidates using each compressor's decomposition structure. The candidates share the same ranks and factor-sharing constraints, which determine the factors that must be selected together.

\subsubsection{\texorpdfstring{D$^2$-MoE}{D2-MoE}}

D$^2$-MoE forms a shared base weight $\overline W$ by Fisher-weighted averaging and compresses the expert-specific delta weights $D_e=W_e-\overline W$ using truncation-aware SVD \citep{gu2025d2moe}. Let $S_e$ be a Cholesky factor of the regularized input Gram matrix for expert $e$. The whitened reconstruction is
\begin{equation}
\widehat W_e=\overline W+(D_eS_e)_rS_e^{-1}.
\label{eq:d2-residual-construction}
\end{equation}
Here, $(D_eS_e)_r$ is the rank-$r$ approximation of $D_eS_e$ obtained by truncated SVD, and $S_e^{-1}$ is absorbed into its right factor. Setting $S_e=I$ gives unwhitened delta factors with the same base and rank. A block configuration selects the factor types for one expert's gate, up, and down delta weights, giving an expert-level compression block.

\subsubsection{MoE-SVD}

MoE-SVD applies activation-weighted SVD, $V$-matrix sharing, and $U$-matrix trimming \citep{li2025moesvd}. For a fixed projection, let $S$ be a Cholesky factor of the regularized input Gram matrix shared across experts. The rank-$r$ truncated SVD gives
\begin{equation}
(W_eS)_r=U_e\Sigma_e V_e^\top.
\label{eq:moesvd-weighted-svd}
\end{equation}
Within sharing group $g$, let $s_g$ denote the most frequently selected expert. MoE-SVD shares its right factor and combines left factors selected by routing frequency into $L_e$ for expert $e$. Absorbing the inverse input transform into the shared right factor gives
\begin{equation}
R_g=V_{s_g}^\top S^{-1},\qquad \widehat W_e=L_eR_g.
\label{eq:moesvd-shared-construction}
\end{equation}
Setting $S=I$ gives the unwhitened construction with the same ranks and sharing and trimming rules. Each projection's shared right factor $R_g$ and associated left factors are selected together, giving a group-level compression block.

\subsubsection{TD-MoE}

TD-MoE stacks the expert weights for each projection type into a three-dimensional tensor $\mathcal T\in\mathbb R^{E\times d_{\mathrm{out}}\times d_{\mathrm{in}}}$ for joint Tucker factorization \citep{xu2026tdmoe}. In the input-whitening configuration used here, let $S$ be a Cholesky factor of the regularized input Gram matrix shared across experts. Right-multiplying each expert slice by $S$ gives
\begin{equation}
\begin{aligned}
\mathcal T_{\mathrm w}&=\mathcal T\times_3 S^\top,\\
\mathcal T_{\mathrm w}&\approx\mathcal G\times_1 A_{\mathrm e}\times_2 A_{\mathrm o}
\times_3\widetilde A_{\mathrm i}.
\end{aligned}
\label{eq:tdmoe-input-whitening}
\end{equation}
Here, $\mathcal G$ is the core tensor; $A_{\mathrm e}$, $A_{\mathrm o}$, and $\widetilde A_{\mathrm i}$ are factor matrices for the expert, output, and input modes; and $\times_j$ denotes the mode-$j$ product. The inverse transform is absorbed into the input factor as $A_{\mathrm i}=S^{-\top}\widetilde A_{\mathrm i}$, yielding
\begin{equation}
\widehat{\mathcal T}
=\mathcal G\times_1 A_{\mathrm e}\times_2 A_{\mathrm o}\times_3 A_{\mathrm i}.
\label{eq:tdmoe-tucker-construction}
\end{equation}
Setting $S=I$ gives the unwhitened construction, which decomposes the original tensor with the same Tucker ranks. The core tensor and all three factor matrices are selected together for each projection type, giving a layer-level compression block.

\subsection{Compression configurations}

We assess AdaWhiten as a plug-in through comparisons within each compressor, using that compressor's compression settings and definition of the nominal compression ratio. For each model and compression level, Unwhitened, Whitened, and AdaWhiten share the same compressed layers, factor ranks, and sharing structure, and therefore have the same parameter count.

\section{Scoring Derivations and Selection Procedure}
\label{app:proofs}

\subsection{Local expert output changes}
\label{app:output-remainder}

\subsubsection{Exact output expansion}
\label{app:expert-output-expansion}

Let $W_{\mathrm g},W_{\mathrm u},W_{\mathrm d}$ be an expert's anchor projection matrices and $\Delta W_{\mathrm g},\Delta W_{\mathrm u},\Delta W_{\mathrm d}$ their changes under block configuration $a$. At a fixed anchor input $h$, write $z_{\mathrm g}=\phi(W_{\mathrm g}h)$ and $z_{\mathrm u}=W_{\mathrm u}h$. Simultaneously changing the three projections gives
\begin{equation}
\begin{aligned}
f_{e,a}(h)
&=(W_{\mathrm d}+\Delta W_{\mathrm d})\\
&\quad\cdot\bigl[\phi((W_{\mathrm g}+\Delta W_{\mathrm g})h)\\
&\qquad\odot((W_{\mathrm u}+\Delta W_{\mathrm u})h)\bigr],\\
\Delta f_{e,a}
&=f_{e,a}(h)-W_{\mathrm d}(z_{\mathrm g}\odot z_{\mathrm u}).
\end{aligned}
\label{eq:expert-finite-response}
\end{equation}
To separate the linear response from higher-order terms, let $D_{\mathrm g}=\operatorname{diag}(\phi'(W_{\mathrm g}h))$ and define
\begin{equation}
\begin{aligned}
\Delta z_{\mathrm g}&=\phi((W_{\mathrm g}+\Delta W_{\mathrm g})h)-z_{\mathrm g},\\
\Delta z_{\mathrm u}&=\Delta W_{\mathrm u}h,\\
R_{\mathrm g}&=\Delta z_{\mathrm g}-D_{\mathrm g}\Delta W_{\mathrm g}h.
\end{aligned}
\label{eq:expert-activation-changes}
\end{equation}
Let $\theta_e$ collect the vectorized projection matrices and $J_e=\partial f_e(h)/\partial\theta_e$ be evaluated at the anchor. Expanding Equation~\ref{eq:expert-finite-response} and collecting terms linear in $\Delta\theta_e$ yields
\begin{equation}
\begin{aligned}
\Delta f_{e,a}&=J_e\Delta\theta_e+R_e,\\
J_e\Delta\theta_e
&=\Delta W_{\mathrm d}(z_{\mathrm g}\odot z_{\mathrm u})\\
&\quad+W_{\mathrm d}[(D_{\mathrm g}\Delta W_{\mathrm g}h)\odot z_{\mathrm u}]\\
&\quad+W_{\mathrm d}(z_{\mathrm g}\odot\Delta z_{\mathrm u}),
\end{aligned}
\label{eq:expert-linear-response}
\end{equation}
with the exact remainder
\begin{equation}
\begin{aligned}
R_e
&=W_{\mathrm d}(R_{\mathrm g}\odot z_{\mathrm u})\\
&\quad+W_{\mathrm d}(\Delta z_{\mathrm g}\odot\Delta z_{\mathrm u})\\
&\quad+\Delta W_{\mathrm d}(\Delta z_{\mathrm g}\odot z_{\mathrm u}
 +z_{\mathrm g}\odot\Delta z_{\mathrm u})\\
&\quad+\Delta W_{\mathrm d}(\Delta z_{\mathrm g}\odot\Delta z_{\mathrm u}).
\end{aligned}
\label{eq:expert-output-remainder}
\end{equation}
The first term contains the nonlinear gate remainder; the remaining terms contain gate--up, down--gate, down--up, and three-projection interactions. If $\phi$ is twice continuously differentiable near $W_{\mathrm g}h$, then $\|R_{\mathrm g}\|_2=O(\|\Delta W_{\mathrm g}h\|_2^2)$ and $\|R_e\|_2=O(\|\Delta\theta_e\|_2^2)$ as $\Delta\theta_e\to0$.

\subsubsection{Relation to weight linearization}
\label{app:weight-linearization}

Fix a layer $\ell$ and sequence $i$, and suppress these indices on $y$, $g$, the token inputs $h_t$, routing weights $r_{e,t}$, and selected-expert sets $\mathcal R_t$. Let $\theta$ collect the layer's expert projection weights, with $J_y=\partial y/\partial\theta$ and $J_e(h_t)=\partial f_e(h_t)/\partial\theta_e$ evaluated at the anchor. Applying the fixed routing weights to Equation~\ref{eq:expert-linear-response} gives
\begin{equation}
\begin{aligned}
v_t
&=\sum_{e\in\mathcal R_t}r_{e,t}J_e(h_t)\Delta\theta_e,\\
R_{y,t}
&=\sum_{e\in\mathcal R_t}r_{e,t}R_e(h_t),\\
v&=J_y\Delta\theta,\\
\Delta y&=v+R_y.
\end{aligned}
\label{eq:layer-output-remainder}
\end{equation}
Here, $v$ and $R_y$ concatenate the corresponding token-wise quantities. By the chain rule,
\begin{equation}
\begin{aligned}
\nabla_\theta\mathcal L^{(i)}&=J_y^\top g,\\
\langle\nabla_\theta\mathcal L^{(i)},\Delta\theta\rangle
&=\langle g,J_y\Delta\theta\rangle\\
&=\langle g,v\rangle,\\
\langle g,\Delta y\rangle-\langle g,v\rangle
&=\langle g,R_y\rangle.
\end{aligned}
\label{eq:weight-output-chain-rule}
\end{equation}
For this fixed layer and sequence, write $J(\Delta y)=J_\ell^{(i)}(\mathbf a_\ell)$ and express the same score as a function of the output change $u$. Using $\widehat F=\widehat F_\ell^{(i)}$ from Appendix~\ref{app:tbf-construction},
\begin{equation}
J(u)=\langle g,u\rangle+\tfrac12u^\top\widehat F u.
\label{eq:output-score-functional}
\end{equation}
Substituting $\Delta y=v+R_y$ and expanding the quadratic form yields
\begin{equation}
\begin{aligned}
J(\Delta y)-J(v)
&=\langle g,R_y\rangle+v^\top\widehat F R_y\\
&\quad+\tfrac12R_y^\top\widehat F R_y.
\end{aligned}
\label{eq:output-score-remainder}
\end{equation}

\subsection{KL expansion and Fisher approximation}
\label{app:tbf-construction}

Let $\mathcal L_\ell^{(i)}(y)$ be teacher KL for sequence $i$ when the anchor's aggregated expert output at layer $\ell$ is replaced by $y$. In a neighborhood with unchanged expert selections and a twice continuously differentiable loss, Taylor expansion at the anchor output gives, with layer and sequence indices suppressed,
\begin{equation}
\Delta\mathcal L
=\langle g,\Delta y\rangle
+\tfrac12\Delta y^\top H\Delta y
+o(\|\Delta y\|^2).
\label{eq:output-kl-expansion}
\end{equation}
\paragraph{Model Fisher.} The block-diagonal curvature estimator in Section~\ref{sec:curvature-correction} is based on the model Fisher. For a fixed layer $\ell$ and sequence $i$, write $y=y_\ell^{(i)}$ and $F=F_\ell^{(i)}$. Let $z_u$ be the anchor prediction logit vector, with $p_u=p_{i,u}^{\mathrm{anc}}=\operatorname{softmax}(z_u)$ and $J_u=\partial z_u/\partial y$ evaluated at the anchor. Linearizing the logits with respect to $y$ and retaining the KL curvature with respect to the logits gives
\begin{equation}
F=\frac1{T_i}\sum_u
J_u^\top\bigl[\operatorname{diag}(p_u)-p_up_u^\top\bigr]J_u.
\label{eq:output-fisher-pullback}
\end{equation}
This matrix is the model Fisher, which equals the generalized Gauss--Newton approximation to $H_\ell^{(i)}$ for this loss \citep{martens2020natural}.

\paragraph{Sampled estimator.} The outer product of the sampled gradient in Equation~\ref{eq:fisher-gradient} estimates this matrix without explicitly forming the logit Jacobians. Write $\xi_u=\nabla_y\log p_u(\widetilde v_u)$ for the gradient at prediction position $u$, with $\widetilde v_u=\widetilde v_{i,u}$ drawn independently from $p_u$. The sampled gradient is $b_\ell^{(i)}=T_i^{-1/2}\sum_u\xi_u$. With the calibration sequence fixed, probability normalization gives $\mathbb E[\xi_u]=\sum_k\nabla_y p_u(k)=0$. Independence of the label draws makes the cross-position expectations $\mathbb E[\xi_u\xi_v^\top]$ vanish for $u\ne v$. Expanding the expected outer product of the sampled gradient yields
\begin{equation}
F_\ell^{(i)}
=\mathbb E[b_\ell^{(i)}b_\ell^{(i)\top}]
=\frac1{T_i}\sum_u\mathbb E[\xi_u\xi_u^\top].
\label{eq:output-model-fisher}
\end{equation}
The factor $1/\sqrt{T_i}$ matches the token-average normalization of KL. Here, $u$ indexes prediction positions, while $t$ indexes output tokens in layer $\ell$; the gradient at an output token can receive contributions from several prediction positions. Keeping the diagonal blocks for these output tokens gives the Fisher estimator $\widehat F_\ell^{(i)}$:
\begin{equation}
\widehat F_\ell^{(i)}
=\operatorname{blockdiag}_t
 (b_{\ell,t}^{(i)}b_{\ell,t}^{(i)\top}).
\label{eq:token-block-fisher}
\end{equation}
Each block retains feature correlations within one output token. Its quadratic form is a squared inner product, yielding the second-order term in Equation~\ref{eq:tbf-sequence-score}.

\subsection{Joint selection within a layer}
\label{app:joint-objective}

We derive the pairwise decomposition of the layer score and the objective change induced by a coordinate update. All output changes and gradient statistics below are evaluated at the same fixed anchor.

\subsubsection{Pairwise decomposition}

Fix a layer $\ell$. For block $c\in\mathcal C_\ell$ and configuration $a\in\mathcal A_c$, write $u_{c,a,t}^{(i)}=\langle b_{\ell,t}^{(i)},\Delta y_{c,a,t}^{(i)}\rangle$. The score for changing this block alone and its calibration mean are
\begin{equation}
\begin{aligned}
j_{c,a}^{(i)}
&=\langle g_\ell^{(i)},\Delta y_{c,a}^{(i)}\rangle
+\tfrac12\sum_t\bigl(u_{c,a,t}^{(i)}\bigr)^2,\\
\bar j_{c,a}&=\frac1n\sum_{i=1}^n j_{c,a}^{(i)}.
\end{aligned}
\label{eq:appendix-block-score}
\end{equation}
For a layer configuration $\mathbf a_\ell$, substitute $\Delta y_\ell^{(i)}=\sum_c\Delta y_{c,a_c}^{(i)}$ into the linear and quadratic score terms. All block sums below run over $\mathcal C_\ell$, giving
\begin{equation}
\begin{aligned}
J_\ell^{(i)}(\mathbf a_\ell)
&=\langle g_\ell^{(i)},\Delta y_\ell^{(i)}\rangle
+\tfrac12\sum_t\Bigl(\sum_c u_{c,a_c,t}^{(i)}\Bigr)^2\\
&=\sum_c j_{c,a_c}^{(i)}
+\sum_{c<d}\sum_t u_{c,a_c,t}^{(i)}u_{d,a_d,t}^{(i)}.
\end{aligned}
\label{eq:block-quadratic-expansion}
\end{equation}
The cross terms have unit coefficient because the factor $2$ from expanding the square cancels $1/2$ in the score. Averaging over sequences yields
\begin{equation}
\begin{aligned}
\bar J_\ell(\mathbf a_\ell)
&=\sum_c\bar j_{c,a_c}+\sum_{c<d}K_{cd}(a_c,a_d),\\
K_{cd}(a,a')
&=\frac1n\sum_{i,t}u_{c,a,t}^{(i)}u_{d,a',t}^{(i)}.
\end{aligned}
\label{eq:appendix-pairwise-objective}
\end{equation}
Here, $a\in\mathcal A_c$ and $a'\in\mathcal A_d$, and $K_{dc}(a',a)=K_{cd}(a,a')$. This is an exact decomposition of the fixed-anchor score. Since $\Delta y_{c,a_c^{\mathrm{anc}}}^{(i)}=0$, we have $\bar j_{c,a_c^{\mathrm{anc}}}=0$ and $K_{cd}(a_c^{\mathrm{anc}},a')=0$; consequently, $\bar J_\ell(\mathbf a_\ell^{\mathrm{anc}})=0$.

\subsubsection{Admissible configurations}

The single-block scores determine which configurations enter the joint search. For $n>1$, their standard error is
\begin{equation}
\mathrm{SE}_{c,a}
=\sqrt{\frac{\sum_i(j_{c,a}^{(i)}-\bar j_{c,a})^2}{n(n-1)}}.
\label{eq:block-score-standard-error}
\end{equation}
We use the relative output-change magnitude $\delta_{c,a}$ from Equation~\ref{eq:relative-perturbation} and its model-wide empirical quantile $Q_\rho(\delta)$. Equations~\ref{eq:reliable-actions}--\ref{eq:admissible-configurations} define the screened set $\mathcal A_c^{\mathrm f}$ and retain the anchor in $\mathcal A_c^{\mathrm{adm}}$.

These sets remain fixed during optimization. Each layer configuration belongs to $\mathcal A_\ell^{\mathrm{adm}}=\prod_{c\in\mathcal C_\ell}\mathcal A_c^{\mathrm{adm}}$. Omitting cross-layer interactions gives the model-level surrogate
\begin{equation}
\widehat{\mathcal L}(\mathbf a)
=\mathcal L(\mathbf a^{\mathrm{anc}})
+\sum_\ell\bar J_\ell(\mathbf a_\ell).
\label{eq:approximate-model-objective}
\end{equation}
The anchor term is constant and each summand depends on a separate layer configuration. Minimizing this surrogate therefore separates into finite optimization problems over $\mathcal A_\ell^{\mathrm{adm}}$, each of which retains its within-layer interaction terms.

\subsubsection{Coordinate updates and termination}

Let $\widehat{\mathbf a}_\ell$ denote the current layer configuration. For a trial replacement $a\in\mathcal A_c^{\mathrm{adm}}$, collect the terms involving block $c$ into the conditional score
\begin{equation}
\bar j_{c,a}^{\mathrm{cond}}=\bar j_{c,a}
+\sum_{\substack{d\in\mathcal C_\ell\\d\ne c}}
K_{cd}(a,\widehat a_d).
\label{eq:conditional-coordinate-score}
\end{equation}
Subtracting the current objective cancels every term that involves only other blocks:
\begin{equation}
\begin{aligned}
&\bar J_\ell(a,\widehat{\mathbf a}_{\ell,-c})
-\bar J_\ell(\widehat{\mathbf a}_\ell)\\
&\qquad=\bar j_{c,a}^{\mathrm{cond}}-\bar j_{c,\widehat a_c}^{\mathrm{cond}}.
\end{aligned}
\label{eq:coordinate-objective-difference}
\end{equation}
Thus, choosing an admissible configuration $a_c^\star$ with the smallest conditional score $\bar j_{c,a}^{\mathrm{cond}}$ implements the coordinate update in Equation~\ref{eq:coordinate-update}.

For numerical tolerance $\epsilon\ge0$, we accept the replacement only when $\bar j_{c,a_c^\star}^{\mathrm{cond}}<\bar j_{c,\widehat a_c}^{\mathrm{cond}}-\epsilon$; otherwise, the current configuration is retained. By Equation~\ref{eq:coordinate-objective-difference}, each accepted update decreases $\bar J_\ell$ by more than $\epsilon$.

Starting from $\mathbf a_\ell^{\mathrm{anc}}$, every accepted update therefore preserves $\bar J_\ell(\widehat{\mathbf a}_\ell)\le0$. Strict descent prevents revisiting a configuration, so the finite domain permits at most $\prod_{c\in\mathcal C_\ell}|\mathcal A_c^{\mathrm{adm}}|-1$ accepted updates.

We visit blocks in a fixed order and stop after a complete sweep with no accepted update or after $S_{\max}=20$ sweeps. Termination by an unchanged sweep yields
\begin{equation}
\begin{gathered}
\bar J_\ell(\widehat{\mathbf a}_\ell)
\le\bar J_\ell(a,\widehat{\mathbf a}_{\ell,-c})+\epsilon,\\
\forall c\in\mathcal C_\ell,\quad
\forall a\in\mathcal A_c^{\mathrm{adm}}.
\end{gathered}
\label{eq:coordinate-termination-condition}
\end{equation}
For $\epsilon=0$, this is a coordinate-wise minimum over the admissible configurations. For $\epsilon>0$, no admissible single-block replacement improves the surrogate by more than $\epsilon$. The conditional scores use cached $\bar j$ and $K$ values, so coordinate updates require only scalar arithmetic.

\subsection{Complete procedure}
\label{app:selection-algorithm}

Algorithm~\ref{alg:adaptive} combines configuration scoring, filtering, and layer-wise selection. The sweep limit is $S_{\max}=20$.

\begin{algorithm}[!htb]
\caption{\method{} factor selection}
\label{alg:adaptive}
\small
\begin{algorithmic}[1]
\Require Teacher $M^0$; unwhitened/whitened factors and
  block configuration sets $\{\mathcal A_c\}$; calibration sequences;
  filtering $\lambda,\rho$; sweep limit $S_{\max}$
\Ensure Selected model configuration $\widehat{\mathbf a}$ and compressed model
\Statex \textbf{Anchor statistics and configuration scoring}
\State Choose the lower-KL uniform configuration as $\mathbf a^{\mathrm{anc}}$
\State Record anchor inputs, routes, and outputs; compute KL gradients $g$ and sampled log-probability gradients $b$ once (Eq.~\ref{eq:fisher-gradient})
\For{each layer $\ell$, block $c\in\mathcal C_\ell$, configuration $a\in\mathcal A_c$, and sequence $i$}
  \State Recompute $\Delta y_{c,a}^{(i)}$ at anchor inputs and routes (Eq.~\ref{eq:local-output-change})
  \State $j_{c,a}^{(i)}\gets\langle g_\ell^{(i)},\Delta y_{c,a}^{(i)}\rangle+\tfrac12\sum_t\langle b_{\ell,t}^{(i)},\Delta y_{c,a,t}^{(i)}\rangle^2$
\EndFor
\Statex \textbf{Configuration filtering}
\State Compute score means $\bar j$, standard errors $\mathrm{SE}$, and relative perturbations $\delta$ (Eq.~\ref{eq:relative-perturbation})
\State Compute $Q_\rho(\delta)$ over non-anchor block configurations across the model
\State Form $\mathcal A_c^{\mathrm f}$ from configurations satisfying
\Statex \hspace{\algorithmicindent}$\bar j_{c,a}<-\lambda\mathrm{SE}_{c,a}$
  and $\delta_{c,a}\le Q_\rho(\delta)$
\State $\mathcal A_c^{\mathrm{adm}}\gets\mathcal A_c^{\mathrm f}\cup\{a_c^{\mathrm{anc}}\}$ for every block $c$
\Statex \textbf{Layer-wise selection and model assembly}
\State $\widehat{\mathbf a}\gets\mathbf a^{\mathrm{anc}}$
\For{each layer $\ell$}
  \State Compute interaction terms $K_{cd}(a,a')$ (Eq.~\ref{eq:pairwise-coefficients}) and form $\bar J_\ell$ (Eq.~\ref{eq:joint-objective-expanded})
  \State Update $\widehat{\mathbf a}_\ell$ by coordinate descent (Eq.~\ref{eq:coordinate-update}) in fixed block order; accept only strict decreases in $\bar J_\ell$
  \State Stop after an unchanged sweep or $S_{\max}$ sweeps
\EndFor
\State \Return $\widehat{\mathbf a}$ and the model assembled from its factors
\end{algorithmic}
\end{algorithm}

\section{Evaluation Protocols}
\label{app:selection}

\subsection{Local Reconstruction Evaluation}
\label{app:local-svd}

Figure~\ref{fig:local-svd} compares unwhitened and Wiki-whitened factors in Mixtral/D$^2$-MoE at 40\% parameter reduction. For each projection and factor type $k\in\{\mathrm U,\mathrm W\}$, we compute the squared output reconstruction error $E_d^k=\sum_{x\in\mathcal X_d}\|(W-\widehat W^k)x\|_2^2$.

Here, $\mathcal X_d$ contains the original model's projection inputs for all valid tokens routed to the expert in domain $d$, including question and choice text or program prompts and reference code. Both constructions use the same inputs and rank, without routing-probability weighting.

\paragraph{Panel (a): across datasets.} We evaluate the illustrated projection using 64 held-out Wiki and 64 C4 sequences of 512 tokens, 128 ARC-Easy questions, and 45 MBPP programs. The plotted error ratio is $R_d=E_d^{\mathrm W}/E_d^{\mathrm U}$; values above 1 favor unwhitened factors, while values below 1 favor whitened factors.

\paragraph{Panel (b): within a layer.} We compare factor preferences across projections in the same MoE layer on ARC-Easy. For each projection, we indicate the factor type with lower squared output reconstruction error and report its relative error reduction compared with the alternative factor type, $G_d=1-\min(E_d^{\mathrm W},E_d^{\mathrm U})/\max(E_d^{\mathrm W},E_d^{\mathrm U})$, as a percentage.

\subsection{Perplexity and Accuracy Evaluation}
\label{app:component-protocol}

We evaluate complete compressed models in BF16. PPL uses 2,048-token contexts on WikiText-2, PTB, and C4. LM Evaluation Harness 0.4.3 provides raw accuracy for the seven zero-shot tasks in the main text.

\subsection{Cross-domain KL Evaluation}
\label{app:cross-domain-protocol}

The cross-domain comparison in Table~\ref{tab:frozen-kl} evaluates how well Wiki-selected Qwen3 configurations at 40\% compression preserve the teacher's predictions on text, multiple-choice questions, and reference code. We use 128 independent Wiki blocks of 512 tokens, 64 validation questions per task for 7MC, and all 90 MBPP validation programs. Vocabulary KL is averaged over tokens within each block or reference program, then equally across blocks or programs. For 7MC, we apply softmax to the summed conditional log-likelihoods of the answer texts and compute teacher-to-student KL over the resulting choice distributions. We average over questions within each task, then equally across tasks.

\subsection{Factor-selection Strategies}
\label{app:selection-baselines}
\label{app:recon}

Table~\ref{tab:selection-strategies} compares uniform factor configurations and adaptive selection strategies based on reconstruction-error and KL objectives on Qwen3 at 40\% compression. All strategies use the same precomputed unwhitened and whitened factors. We describe them in table order below.

\paragraph{Unwhitened.} Every compressed block uses unwhitened factors for its gate, up, and down projections. These factors are constructed without calibration whitening using each compressor's native decomposition (Appendix~\ref{app:compressor-integration}).

\paragraph{Whitened.} Every compressed block uses whitened factors for its gate, up, and down projections. Their construction uses Wiki calibration activations to weight reconstruction error, following the whitening procedure of each compressor (Appendix~\ref{app:compressor-integration}).

\paragraph{Adaptive.} Each gate, up, and down projection can use either unwhitened or whitened factors, giving eight factor-type combinations per compressed block. These combinations are selected jointly within each layer to minimize layer-output reconstruction error. The objective is
\begin{equation}
\min_{\mathbf a_\ell}
\bigl\|\widehat y_\ell(\mathbf a_\ell)-y_\ell^0\bigr\|_F^2,
\label{eq:reconstruction-selection-objective}
\end{equation}
where $\widehat y_\ell(\mathbf a_\ell)$ and $y_\ell^0$ are the compressed and uncompressed layer outputs on the calibration data, evaluated at the same cached inputs and routes.

\paragraph{Projection-tied.} The gate, up, and down projections share one factor type within each compressed block, either unwhitened or whitened, while different blocks may use different factor types. The two combinations per block are selected jointly within each layer to minimize the layer-joint KL score.

\paragraph{\method{}.} The gate, up, and down projections can each use unwhitened or whitened factors, allowing factor types to differ both within and across compressed blocks. The eight combinations per block are selected jointly within each layer to minimize the layer-joint KL score.

Adaptive, Projection-tied, and \method{} use the layer-wise coordinate-descent procedure in Section~\ref{sec:configuration-selection} to optimize their respective objectives.

\begin{figure*}[!t]
\centering
\includegraphics[width=.94\textwidth]{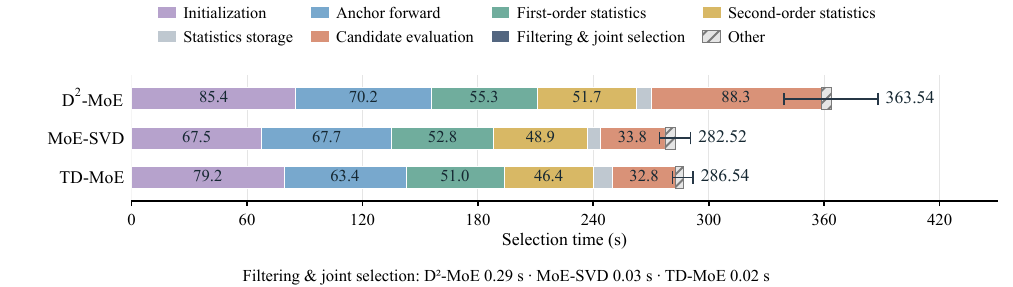}
\caption{AdaWhiten selection time on Qwen3 at 40\% compression. Stacks show mean stage times over three runs; error bars indicate the sample standard deviation of total time.}
\label{fig:selection-cost}
\end{figure*}

\begingroup
\setlength{\abovedisplayskip}{4pt plus 1pt minus 1pt}
\setlength{\belowdisplayskip}{4pt plus 1pt minus 1pt}
\setlength{\abovedisplayshortskip}{3pt plus 1pt minus 1pt}
\setlength{\belowdisplayshortskip}{3pt plus 1pt minus 1pt}
\subsection{KL-scoring Ablations}
\label{app:scoring-ablation-protocol}

Table~\ref{tab:scoring-ablation} compares the full \method{} score with two ablations on Qwen3 at 40\% compression, examining the roles of exact local output recomputation and the second-order KL term. It reports measured calibration KL and KL prediction error for the complete configuration selected by each variant.

The scores below use the teacher-KL gradient $g$ and the token-block Fisher estimate $\widehat F$, both evaluated at the anchor.

\paragraph{\method{}.} The full score uses the exact local output change $\Delta y$ in both the first-order KL term and the Fisher quadratic term:
\[
\langle g,\Delta y\rangle+\tfrac12\Delta y^\top\widehat F\Delta y.
\]

\paragraph{w/o EO.} This variant replaces $\Delta y$ with its first-order approximation $J_y\Delta\theta$ in both score terms:
\[
\langle g,J_y\Delta\theta\rangle
+\tfrac12(J_y\Delta\theta)^\top\widehat F(J_y\Delta\theta).
\]
Here, $\Delta\theta$ is the weight change and $J_y$ is the output Jacobian with respect to the weights at the anchor.

\paragraph{w/o SO.} This variant retains the exact local output change in the first-order KL term and omits the Fisher quadratic term, giving the score
\[
\langle g,\Delta y\rangle.
\]

Predicted KL is obtained by adding the sum of layer scores to the anchor KL. Prediction error is the absolute difference between predicted and measured mean KL, evaluated on the same calibration sequences for each variant's selected configuration.

\endgroup

\subsection{Timing Protocol and Breakdown}
\label{app:offline-cost-protocol}

\paragraph{Measurement setup.} Table~\ref{tab:selection-cost-comparison} reports base compression, \method{} selection, and an exact-KL reference cost on Qwen3 at 40\% compression using two A100 80GB GPUs. Base compression time sums calibration and construction costs for both candidate factor sets and their corresponding weights. AdaWhiten is timed from teacher preparation through anchor comparison, statistics collection, and selection, ending with the selected configuration and candidate weights. For AdaWhiten, we report means over three warmed measurements, with sample standard deviations in Figure~\ref{fig:selection-cost}. Both base compression and selection exclude checkpoint loading and final model assembly.

\begin{table*}[!t]
\centering
{\fontsize{6.5}{7.3}\selectfont
\setlength{\tabcolsep}{2pt}\renewcommand{\arraystretch}{1.0}
\def\ArrTableBody{
\toprule
\multicolumn{3}{c|}{} & \multicolumn{4}{c|}{PPL $\downarrow$} & \multicolumn{8}{c}{Accuracy (\%) $\uparrow$} \\
\cmidrule(lr){4-7}\cmidrule(lr){8-15}
Model & Ratio & Factors & Wiki. & PTB & C4 & Avg. & Openb. & ARC-e & WinoG. & HellaS. & ARC-c & PIQA & MathQA & Avg. \\
\midrule
\cellcolor{white} & \cellcolor{white} & Unwhitened & 12.38 & 20.99 & 20.02 & 17.33 & 30.00 & 78.83 & 69.53 & 49.31 & 47.78 & 75.46 & 49.85 & 57.25 \\
\cellcolor{white} & \cellcolor{white} & Whitened & 10.55 & 19.18 & 18.90 & 15.64 & 32.40 & 75.76 & 70.32 & 50.70 & 46.08 & 75.24 & 47.47 & 56.85 \\
\rowcolor{black!5}\cellcolor{white} & \cellcolor{white}\multirow{-3}{*}{20\%} & AdaWhiten & 10.15 & 18.39 & 18.32 & \textbf{15.06} & 31.80 & 77.48 & 69.77 & 51.17 & 48.81 & 75.57 & 48.74 & \textbf{57.62} \\
\noalign{\vskip0.3pt}\cline{2-15}\noalign{\vskip1pt}
\cellcolor{white} & \cellcolor{white} & Unwhitened & 20.32 & 35.52 & 33.83 & 29.01 & 24.80 & 73.36 & 64.64 & 39.01 & 41.38 & 70.29 & 42.41 & 50.84 \\
\cellcolor{white} & \cellcolor{white} & Whitened & 13.11 & 25.98 & 27.41 & 21.06 & 27.80 & 72.35 & 67.09 & 42.14 & 40.44 & 70.02 & 35.61 & 50.78 \\
\rowcolor{black!5}\cellcolor{white} & \cellcolor{white}\multirow{-3}{*}{40\%} & AdaWhiten & 12.63 & 24.54 & 25.89 & \textbf{20.02} & 27.80 & 75.55 & 67.72 & 43.45 & 44.71 & 71.16 & 38.32 & \textbf{52.67} \\
\noalign{\vskip0.3pt}\cline{2-15}\noalign{\vskip1pt}
\cellcolor{white} & \cellcolor{white} & Unwhitened & 46.23 & 75.67 & 77.47 & 64.71 & 15.80 & 50.29 & 53.83 & 30.59 & 25.51 & 62.08 & 28.74 & 38.12 \\
\cellcolor{white} & \cellcolor{white} & Whitened & 20.41 & 46.06 & 53.16 & 36.84 & 21.60 & 54.76 & 60.69 & 32.95 & 26.62 & 62.13 & 26.10 & 40.69 \\
\rowcolor{black!5}\cellcolor{white}\multirow{-9}{*}[1.3pt]{\shortstack{Qwen3-\\30B-A3B}} & \cellcolor{white}\multirow{-3}{*}{60\%} & AdaWhiten & 21.02 & 44.05 & 48.73 & \textbf{35.60} & 23.20 & 59.76 & 59.59 & 34.71 & 32.25 & 63.06 & 27.87 & \textbf{42.92} \\
\specialrule{0.5pt}{1pt}{1pt}
\cellcolor{white} & \cellcolor{white} & Unwhitened & 5.31 & 20.92 & 8.68 & 9.88 & 31.60 & 78.70 & 73.32 & 62.00 & 48.72 & 80.20 & 37.15 & 58.81 \\
\cellcolor{white} & \cellcolor{white} & Whitened & 4.81 & 17.56 & 8.56 & 8.98 & 32.40 & 80.01 & 72.93 & 59.65 & 48.98 & 79.49 & 37.32 & 58.68 \\
\rowcolor{black!5}\cellcolor{white} & \cellcolor{white}\multirow{-3}{*}{20\%} & AdaWhiten & 4.85 & 17.20 & 8.52 & \textbf{8.92} & 31.20 & 79.80 & 74.51 & 60.12 & 49.06 & 80.41 & 37.69 & \textbf{58.97} \\
\noalign{\vskip0.3pt}\cline{2-15}\noalign{\vskip1pt}
\cellcolor{white} & \cellcolor{white} & Unwhitened & 6.27 & 24.91 & 9.86 & 11.54 & 28.40 & 76.26 & 73.16 & 58.56 & 45.31 & 78.02 & 34.07 & 56.26 \\
\cellcolor{white} & \cellcolor{white} & Whitened & 5.53 & 20.36 & 9.86 & 10.35 & 31.20 & 75.97 & 73.09 & 55.41 & 44.11 & 76.71 & 33.74 & 55.75 \\
\rowcolor{black!5}\cellcolor{white} & \cellcolor{white}\multirow{-3}{*}{40\%} & AdaWhiten & 5.59 & 20.45 & 9.71 & \textbf{10.35} & 30.60 & 76.89 & 73.32 & 56.49 & 45.99 & 77.69 & 33.74 & \textbf{56.39} \\
\noalign{\vskip0.3pt}\cline{2-15}\noalign{\vskip1pt}
\cellcolor{white} & \cellcolor{white} & Unwhitened & 8.04 & 33.81 & 12.21 & 14.92 & 26.20 & 71.76 & 67.64 & 53.27 & 38.91 & 74.97 & 30.28 & \textbf{51.86} \\
\cellcolor{white} & \cellcolor{white} & Whitened & 7.16 & 29.83 & 13.01 & 14.06 & 26.00 & 67.93 & 69.53 & 48.41 & 36.01 & 72.31 & 29.55 & 49.96 \\
\rowcolor{black!5}\cellcolor{white}\multirow{-9}{*}[1.3pt]{\shortstack{Mixtral-\\8$\times$7B}} & \cellcolor{white}\multirow{-3}{*}{60\%} & AdaWhiten & 7.04 & 27.14 & 12.06 & \textbf{13.21} & 25.60 & 70.66 & 70.48 & 51.27 & 38.31 & 73.72 & 30.55 & 51.52 \\
\specialrule{0.5pt}{1pt}{1pt}
\cellcolor{white} & \cellcolor{white} & Unwhitened & 6.54 & 9.85 & 9.93 & 8.61 & 31.60 & 77.65 & 75.37 & 60.52 & 47.27 & 80.36 & 39.56 & 58.91 \\
\cellcolor{white} & \cellcolor{white} & Whitened & 6.29 & 9.76 & 10.21 & 8.56 & 31.40 & 77.40 & 75.30 & 60.14 & 46.50 & 79.92 & 40.54 & 58.74 \\
\rowcolor{black!5}\cellcolor{white} & \cellcolor{white}\multirow{-3}{*}{20\%} & AdaWhiten & 6.31 & 9.77 & 10.16 & \textbf{8.55} & 31.00 & 77.86 & 75.69 & 60.58 & 47.78 & 79.98 & 40.40 & \textbf{59.04} \\
\noalign{\vskip0.3pt}\cline{2-15}\noalign{\vskip1pt}
\cellcolor{white} & \cellcolor{white} & Unwhitened & 7.34 & 10.68 & 11.35 & 9.62 & 32.00 & 78.70 & 76.80 & 58.08 & 47.95 & 80.25 & 39.66 & \textbf{59.06} \\
\cellcolor{white} & \cellcolor{white} & Whitened & 6.75 & 10.53 & 11.90 & 9.46 & 30.40 & 76.89 & 76.87 & 56.69 & 46.93 & 78.45 & 38.73 & 57.85 \\
\rowcolor{black!5}\cellcolor{white} & \cellcolor{white}\multirow{-3}{*}{40\%} & AdaWhiten & 6.78 & 10.52 & 11.79 & \textbf{9.44} & 32.40 & 78.32 & 76.72 & 56.92 & 48.04 & 78.78 & 39.06 & 58.61 \\
\noalign{\vskip0.3pt}\cline{2-15}\noalign{\vskip1pt}
\cellcolor{white} & \cellcolor{white} & Unwhitened & 10.58 & 15.79 & 16.67 & 14.07 & 28.80 & 75.55 & 76.01 & 51.22 & 45.14 & 75.46 & 36.55 & \textbf{55.53} \\
\cellcolor{white} & \cellcolor{white} & Whitened & 8.28 & 14.60 & 16.66 & 12.63 & 29.80 & 73.40 & 75.30 & 49.62 & 44.88 & 74.81 & 34.07 & 54.55 \\
\rowcolor{black!5}\cellcolor{white}\multirow{-9}{*}[1.3pt]{\shortstack{Qwen2-\\57B-A14B}} & \cellcolor{white}\multirow{-3}{*}{60\%} & AdaWhiten & 8.31 & 14.46 & 16.49 & \textbf{12.56} & 29.40 & 75.00 & 75.61 & 49.73 & 45.90 & 74.70 & 34.84 & 55.03 \\
\bottomrule
} % ArrTableBody
\setbox0=\hbox{\begin{tabular}{c|c|l|cccc|cccccccc}\ArrTableBody\end{tabular}}
\setlength{\tabcolsep}{\dimexpr\tabcolsep+(\linewidth-\wd0)/30\relax}
\begin{tabular}{c|c|l|cccc|cccccccc}\ArrTableBody\end{tabular}}
\caption{Perplexity and zero-shot accuracy with D$^2$-MoE. Shading identifies \method{}; bold marks the best Avg. PPL and Avg. Acc. for each model and compression ratio.}
\label{tab:main-d2moe}
\end{table*}

\begin{table*}[!t]
\centering
{\fontsize{6.5}{7.3}\selectfont
\setlength{\tabcolsep}{2pt}\renewcommand{\arraystretch}{1.0}
\def\ArrTableBody{
\toprule
\multicolumn{3}{c|}{} & \multicolumn{4}{c|}{PPL $\downarrow$} & \multicolumn{8}{c}{Accuracy (\%) $\uparrow$} \\
\cmidrule(lr){4-7}\cmidrule(lr){8-15}
Model & Ratio & Factors & Wiki. & PTB & C4 & Avg. & Openb. & ARC-e & WinoG. & HellaS. & ARC-c & PIQA & MathQA & Avg. \\
\midrule
\cellcolor{white} & \cellcolor{white} & Unwhitened & 11.75 & 20.66 & 20.77 & 17.15 & 32.00 & 77.65 & 69.14 & 53.60 & 50.17 & 77.20 & 41.68 & 57.35 \\
\cellcolor{white} & \cellcolor{white} & Whitened & 11.78 & 20.71 & 20.76 & 17.17 & 32.80 & 77.61 & 68.43 & 53.55 & 47.87 & 77.48 & 40.13 & 56.84 \\
\rowcolor{black!5}\cellcolor{white} & \cellcolor{white}\multirow{-3}{*}{20\%} & AdaWhiten & 11.55 & 19.86 & 20.44 & \textbf{16.74} & 32.40 & 77.82 & 69.22 & 53.79 & 49.23 & 77.58 & 41.41 & \textbf{57.35} \\
\noalign{\vskip0.3pt}\cline{2-15}\noalign{\vskip1pt}
\cellcolor{white} & \cellcolor{white} & Unwhitened & 16.58 & 28.37 & 27.22 & 23.39 & 25.00 & 67.38 & 63.22 & 43.97 & 34.98 & 71.71 & 28.21 & 47.78 \\
\cellcolor{white} & \cellcolor{white} & Whitened & 15.21 & 25.73 & 25.74 & 21.60 & 25.00 & 68.81 & 63.14 & 45.02 & 36.26 & 72.42 & 29.28 & 48.56 \\
\rowcolor{black!5}\cellcolor{white} & \cellcolor{white}\multirow{-3}{*}{40\%} & AdaWhiten & 14.74 & 24.94 & 25.11 & \textbf{20.98} & 25.60 & 69.36 & 64.17 & 45.52 & 37.12 & 72.03 & 29.88 & \textbf{49.10} \\
\noalign{\vskip0.3pt}\cline{2-15}\noalign{\vskip1pt}
\cellcolor{white} & \cellcolor{white} & Unwhitened & 35.24 & 50.82 & 52.16 & 45.38 & 18.80 & 52.90 & 56.43 & 34.63 & 22.61 & 64.42 & 23.45 & 39.04 \\
\cellcolor{white} & \cellcolor{white} & Whitened & 28.12 & 42.82 & 47.07 & 38.41 & 19.60 & 54.97 & 57.54 & 35.93 & 25.68 & 65.72 & 23.42 & 40.41 \\
\rowcolor{black!5}\cellcolor{white}\multirow{-9}{*}[1.3pt]{\shortstack{Qwen3-\\30B-A3B}} & \cellcolor{white}\multirow{-3}{*}{60\%} & AdaWhiten & 24.99 & 37.71 & 42.61 & \textbf{34.24} & 22.00 & 57.91 & 58.56 & 37.08 & 26.79 & 65.89 & 23.25 & \textbf{41.64} \\
\specialrule{0.5pt}{1pt}{1pt}
\cellcolor{white} & \cellcolor{white} & Unwhitened & 5.53 & 21.48 & 8.92 & 10.19 & 29.20 & 78.28 & 74.74 & 57.47 & 47.95 & 78.94 & 36.42 & \textbf{57.57} \\
\cellcolor{white} & \cellcolor{white} & Whitened & 5.36 & 20.88 & 8.99 & 10.02 & 27.80 & 78.83 & 72.45 & 55.97 & 47.78 & 78.45 & 36.72 & 56.86 \\
\rowcolor{black!5}\cellcolor{white} & \cellcolor{white}\multirow{-3}{*}{20\%} & AdaWhiten & 5.38 & 20.93 & 8.89 & \textbf{10.00} & 28.40 & 78.58 & 73.64 & 56.33 & 47.18 & 79.11 & 36.88 & 57.16 \\
\noalign{\vskip0.3pt}\cline{2-15}\noalign{\vskip1pt}
\cellcolor{white} & \cellcolor{white} & Unwhitened & 8.20 & 37.82 & 12.53 & 15.72 & 24.00 & 70.12 & 69.14 & 48.31 & 38.05 & 74.48 & 29.28 & 50.48 \\
\cellcolor{white} & \cellcolor{white} & Whitened & 6.99 & 30.01 & 12.57 & 13.81 & 24.60 & 70.24 & 69.93 & 44.48 & 38.91 & 73.45 & 29.85 & 50.21 \\
\rowcolor{black!5}\cellcolor{white} & \cellcolor{white}\multirow{-3}{*}{40\%} & AdaWhiten & 7.09 & 32.05 & 11.38 & \textbf{13.72} & 24.80 & 69.44 & 70.48 & 49.24 & 37.71 & 74.54 & 29.41 & \textbf{50.80} \\
\noalign{\vskip0.3pt}\cline{2-15}\noalign{\vskip1pt}
\cellcolor{white} & \cellcolor{white} & Unwhitened & 75.35 & 280.01 & 69.64 & 113.68 & 20.40 & 46.13 & 55.80 & 33.24 & 23.63 & 62.30 & 23.58 & 37.87 \\
\cellcolor{white} & \cellcolor{white} & Whitened & 14.71 & 120.47 & 44.69 & 42.95 & 18.60 & 51.14 & 57.70 & 32.67 & 23.04 & 63.00 & 23.48 & 38.52 \\
\rowcolor{black!5}\cellcolor{white}\multirow{-9}{*}[1.3pt]{\shortstack{Mixtral-\\8$\times$7B}} & \cellcolor{white}\multirow{-3}{*}{60\%} & AdaWhiten & 17.54 & 100.39 & 30.16 & \textbf{37.59} & 18.80 & 50.51 & 56.91 & 34.70 & 22.95 & 63.49 & 23.82 & \textbf{38.74} \\
\specialrule{0.5pt}{1pt}{1pt}
\cellcolor{white} & \cellcolor{white} & Unwhitened & 6.67 & 10.27 & 10.21 & 8.87 & 31.80 & 76.09 & 72.69 & 58.94 & 45.99 & 79.27 & 39.70 & 57.78 \\
\cellcolor{white} & \cellcolor{white} & Whitened & 6.63 & 10.17 & 10.10 & 8.80 & 32.40 & 77.40 & 71.11 & 59.27 & 48.21 & 79.76 & 39.56 & 58.25 \\
\rowcolor{black!5}\cellcolor{white} & \cellcolor{white}\multirow{-3}{*}{20\%} & AdaWhiten & 6.61 & 10.17 & 10.09 & \textbf{8.79} & 32.20 & 77.06 & 71.74 & 59.28 & 48.38 & 80.09 & 39.70 & \textbf{58.35} \\
\noalign{\vskip0.3pt}\cline{2-15}\noalign{\vskip1pt}
\cellcolor{white} & \cellcolor{white} & Unwhitened & 9.50 & 15.21 & 14.98 & 12.93 & 28.60 & 68.64 & 67.48 & 51.07 & 39.25 & 74.43 & 35.81 & 52.18 \\
\cellcolor{white} & \cellcolor{white} & Whitened & 7.93 & 12.03 & 12.83 & 10.70 & 29.40 & 75.08 & 69.14 & 54.21 & 45.99 & 77.53 & 34.57 & 55.13 \\
\rowcolor{black!5}\cellcolor{white} & \cellcolor{white}\multirow{-3}{*}{40\%} & AdaWhiten & 7.90 & 12.00 & 12.79 & \textbf{10.66} & 30.60 & 75.34 & 69.22 & 54.38 & 45.48 & 77.26 & 35.24 & \textbf{55.36} \\
\noalign{\vskip0.3pt}\cline{2-15}\noalign{\vskip1pt}
\cellcolor{white} & \cellcolor{white} & Unwhitened & 14.00 & 22.89 & 22.08 & 19.20 & 24.40 & 65.07 & 65.90 & 44.08 & 36.77 & 72.69 & 29.55 & 48.35 \\
\cellcolor{white} & \cellcolor{white} & Whitened & 11.12 & 17.57 & 19.05 & 15.50 & 26.20 & 70.62 & 68.03 & 45.89 & 42.15 & 74.65 & 30.45 & 51.14 \\
\rowcolor{black!5}\cellcolor{white}\multirow{-9}{*}[1.3pt]{\shortstack{Qwen2-\\57B-A14B}} & \cellcolor{white}\multirow{-3}{*}{60\%} & AdaWhiten & 10.81 & 17.09 & 18.36 & \textbf{15.03} & 26.60 & 71.46 & 68.35 & 46.75 & 42.24 & 75.57 & 30.99 & \textbf{51.71} \\
\bottomrule
} % ArrTableBody
\setbox0=\hbox{\begin{tabular}{c|c|l|cccc|cccccccc}\ArrTableBody\end{tabular}}
\setlength{\tabcolsep}{\dimexpr\tabcolsep+(\linewidth-\wd0)/30\relax}
\begin{tabular}{c|c|l|cccc|cccccccc}\ArrTableBody\end{tabular}}
\caption{Perplexity and zero-shot accuracy with MoE-SVD. Shading identifies \method{}; bold marks the best Avg. PPL and Avg. Acc. for each model and compression ratio.}
\label{tab:main-moe-svd}
\end{table*}

\begin{table*}[!t]
\centering
{\fontsize{6.5}{7.3}\selectfont
\setlength{\tabcolsep}{2pt}\renewcommand{\arraystretch}{1.0}
\def\ArrTableBody{
\toprule
\multicolumn{3}{c|}{} & \multicolumn{4}{c|}{PPL $\downarrow$} & \multicolumn{8}{c}{Accuracy (\%) $\uparrow$} \\
\cmidrule(lr){4-7}\cmidrule(lr){8-15}
Model & Ratio & Factors & Wiki. & PTB & C4 & Avg. & Openb. & ARC-e & WinoG. & HellaS. & ARC-c & PIQA & MathQA & Avg. \\
\midrule
\cellcolor{white} & \cellcolor{white} & Unwhitened & 13.97 & 25.24 & 21.91 & 19.77 & 26.80 & 77.95 & 62.04 & 51.87 & 48.98 & 76.93 & 44.59 & \textbf{55.59} \\
\cellcolor{white} & \cellcolor{white} & Whitened & 15.64 & 26.41 & 23.76 & 21.41 & 25.20 & 77.31 & 61.96 & 51.68 & 48.81 & 76.28 & 41.54 & 54.68 \\
\rowcolor{black!5}\cellcolor{white} & \cellcolor{white}\multirow{-3}{*}{20\%} & AdaWhiten & 13.91 & 24.70 & 21.89 & \textbf{19.59} & 27.40 & 77.95 & 62.43 & 51.73 & 49.23 & 76.93 & 42.75 & 55.49 \\
\noalign{\vskip0.3pt}\cline{2-15}\noalign{\vskip1pt}
\cellcolor{white} & \cellcolor{white} & Unwhitened & 27.41 & 36.88 & 33.99 & 32.51 & 22.00 & 67.97 & 55.41 & 41.91 & 34.13 & 71.93 & 29.58 & 46.13 \\
\cellcolor{white} & \cellcolor{white} & Whitened & 32.25 & 41.62 & 38.61 & 37.28 & 19.80 & 66.92 & 55.01 & 40.66 & 32.08 & 71.38 & 27.74 & 44.80 \\
\rowcolor{black!5}\cellcolor{white} & \cellcolor{white}\multirow{-3}{*}{40\%} & AdaWhiten & 26.55 & 35.70 & 33.58 & \textbf{31.69} & 20.40 & 68.43 & 56.91 & 41.88 & 35.07 & 72.14 & 29.41 & \textbf{46.32} \\
\noalign{\vskip0.3pt}\cline{2-15}\noalign{\vskip1pt}
\cellcolor{white} & \cellcolor{white} & Unwhitened & 77.44 & 75.20 & 86.91 & 79.69 & 17.60 & 48.40 & 51.30 & 33.16 & 24.40 & 64.31 & 23.22 & \textbf{37.48} \\
\cellcolor{white} & \cellcolor{white} & Whitened & 83.45 & 75.45 & 91.42 & 83.18 & 16.80 & 48.36 & 51.22 & 32.87 & 22.27 & 63.98 & 22.24 & 36.82 \\
\rowcolor{black!5}\cellcolor{white}\multirow{-9}{*}[1.3pt]{\shortstack{Qwen3-\\30B-A3B}} & \cellcolor{white}\multirow{-3}{*}{60\%} & AdaWhiten & 71.30 & 69.76 & 81.26 & \textbf{73.94} & 17.00 & 48.27 & 51.14 & 33.22 & 22.95 & 63.93 & 22.61 & 37.02 \\
\specialrule{0.5pt}{1pt}{1pt}
\cellcolor{white} & \cellcolor{white} & Unwhitened & 5.28 & 19.95 & 8.53 & 9.65 & 31.80 & 80.30 & 74.59 & 59.59 & 50.00 & 79.54 & 37.42 & \textbf{59.03} \\
\cellcolor{white} & \cellcolor{white} & Whitened & 5.20 & 19.71 & 8.58 & 9.58 & 31.80 & 80.09 & 75.30 & 59.06 & 49.91 & 78.84 & 37.99 & 59.00 \\
\rowcolor{black!5}\cellcolor{white} & \cellcolor{white}\multirow{-3}{*}{20\%} & AdaWhiten & 5.21 & 19.78 & 8.53 & \textbf{9.58} & 32.20 & 79.97 & 74.59 & 59.16 & 50.34 & 79.33 & 37.52 & 59.01 \\
\noalign{\vskip0.3pt}\cline{2-15}\noalign{\vskip1pt}
\cellcolor{white} & \cellcolor{white} & Unwhitened & 6.53 & 26.55 & 9.93 & 11.98 & 28.60 & 74.45 & 72.61 & 55.49 & 44.20 & 76.61 & 32.16 & \textbf{54.87} \\
\cellcolor{white} & \cellcolor{white} & Whitened & 6.27 & 25.87 & 10.28 & 11.86 & 27.20 & 73.27 & 72.77 & 53.14 & 43.60 & 75.24 & 32.83 & 54.01 \\
\rowcolor{black!5}\cellcolor{white} & \cellcolor{white}\multirow{-3}{*}{40\%} & AdaWhiten & 6.27 & 25.46 & 10.11 & \textbf{11.73} & 27.20 & 73.65 & 72.61 & 54.13 & 43.94 & 76.28 & 32.33 & 54.31 \\
\noalign{\vskip0.3pt}\cline{2-15}\noalign{\vskip1pt}
\cellcolor{white} & \cellcolor{white} & Unwhitened & 13.95 & 65.58 & 19.05 & 25.93 & 25.20 & 60.90 & 63.93 & 43.53 & 31.91 & 68.93 & 24.82 & 45.60 \\
\cellcolor{white} & \cellcolor{white} & Whitened & 9.18 & 58.39 & 20.82 & 22.35 & 22.60 & 63.34 & 64.64 & 40.45 & 31.23 & 68.06 & 26.47 & 45.26 \\
\rowcolor{black!5}\cellcolor{white}\multirow{-9}{*}[1.3pt]{\shortstack{Mixtral-\\8$\times$7B}} & \cellcolor{white}\multirow{-3}{*}{60\%} & AdaWhiten & 9.55 & 47.59 & 15.76 & \textbf{19.28} & 23.80 & 63.26 & 66.38 & 44.61 & 32.08 & 69.64 & 26.57 & \textbf{46.62} \\
\specialrule{0.5pt}{1pt}{1pt}
\cellcolor{white} & \cellcolor{white} & Unwhitened & 6.53 & 10.16 & 10.08 & 8.74 & 31.40 & 77.61 & 71.74 & 59.29 & 47.44 & 79.98 & 37.29 & 57.82 \\
\cellcolor{white} & \cellcolor{white} & Whitened & 6.66 & 10.27 & 10.28 & 8.89 & 30.80 & 76.14 & 72.38 & 58.54 & 47.35 & 79.71 & 38.59 & 57.64 \\
\rowcolor{black!5}\cellcolor{white} & \cellcolor{white}\multirow{-3}{*}{20\%} & AdaWhiten & 6.53 & 10.15 & 10.08 & \textbf{8.74} & 31.40 & 77.40 & 72.61 & 59.31 & 47.35 & 79.71 & 37.05 & \textbf{57.83} \\
\noalign{\vskip0.3pt}\cline{2-15}\noalign{\vskip1pt}
\cellcolor{white} & \cellcolor{white} & Unwhitened & 7.85 & 12.10 & 12.75 & 10.66 & 30.00 & 76.05 & 70.48 & 54.50 & 46.08 & 78.29 & 36.05 & \textbf{55.92} \\
\cellcolor{white} & \cellcolor{white} & Whitened & 8.04 & 12.43 & 13.32 & 11.00 & 30.60 & 75.46 & 69.93 & 53.44 & 45.65 & 77.80 & 34.27 & 55.31 \\
\rowcolor{black!5}\cellcolor{white} & \cellcolor{white}\multirow{-3}{*}{40\%} & AdaWhiten & 7.80 & 12.05 & 12.82 & \textbf{10.64} & 30.40 & 75.51 & 70.56 & 54.60 & 44.54 & 78.45 & 36.05 & 55.73 \\
\noalign{\vskip0.3pt}\cline{2-15}\noalign{\vskip1pt}
\cellcolor{white} & \cellcolor{white} & Unwhitened & 11.87 & 19.15 & 19.86 & 16.53 & 27.60 & 73.44 & 68.03 & 45.57 & 42.75 & 75.63 & 31.29 & 52.04 \\
\cellcolor{white} & \cellcolor{white} & Whitened & 12.28 & 19.91 & 20.79 & 17.19 & 27.60 & 72.43 & 68.67 & 44.33 & 42.32 & 73.99 & 29.72 & 51.29 \\
\rowcolor{black!5}\cellcolor{white}\multirow{-9}{*}[1.3pt]{\shortstack{Qwen2-\\57B-A14B}} & \cellcolor{white}\multirow{-3}{*}{60\%} & AdaWhiten & 11.64 & 18.76 & 19.87 & \textbf{16.31} & 28.60 & 73.86 & 69.06 & 45.51 & 43.77 & 75.63 & 31.06 & \textbf{52.50} \\
\bottomrule
} % ArrTableBody
\setbox0=\hbox{\begin{tabular}{c|c|l|cccc|cccccccc}\ArrTableBody\end{tabular}}
\setlength{\tabcolsep}{\dimexpr\tabcolsep+(\linewidth-\wd0)/30\relax}
\begin{tabular}{c|c|l|cccc|cccccccc}\ArrTableBody\end{tabular}}
\caption{Perplexity and zero-shot accuracy with TD-MoE. Shading identifies \method{}; bold marks the best Avg. PPL and Avg. Acc. for each model and compression ratio.}
\label{tab:main-tdmoe}
\end{table*}

\paragraph{Exact KL reference cost.} Using the same scoring inputs and precomputed teacher outputs, we measure full-model forward and KL evaluation for 16 fixed non-anchor block configurations per method, each applied separately to the anchor. We average over three warmed repetitions and scale the mean per-configuration time by the total number of non-anchor configurations. This estimates one evaluation of the full candidate pool at the fixed anchor; iterative search would require further evaluations.

\paragraph{Stage breakdown.} Figure~\ref{fig:selection-cost} divides selection time into eight stages. \emph{Initialization} prepares teacher outputs and compares the two uniform endpoints to choose the anchor. \emph{Anchor forward} builds the computation graph, followed by \emph{first-order statistics} for KL gradients and \emph{second-order statistics} for Fisher curvature. \emph{Statistics storage} caches activations and gradients for reuse.

\emph{Candidate evaluation} covers candidate preparation and transfer, local output recomputation, and scoring. \emph{Filtering and joint selection} screen candidates and optimize factor choices within each layer, taking less than 0.4 seconds per method. \emph{Other} covers the remaining workflow overhead. The eight stages sum to the total selection time.

\section{Additional Experimental Results}
\label{app:additional-results}

\subsection{Detailed Perplexity and Accuracy Results}
\label{app:full-results}

Tables~\ref{tab:main-d2moe}--\ref{tab:main-tdmoe} report per-domain perplexity and per-task accuracy for Unwhitened, Whitened, and \method{}.

\subsection{Cross-domain KL Results}
\label{app:mechanism}
Table~\ref{tab:cross-domain-detail} expands the Qwen3, 40\% compression comparison in Table~\ref{tab:frozen-kl} into per-task 7MC KL values, alongside Wiki and MBPP results. It compares Unwhitened, Whitened, and Wiki-selected \method{} using the sampling and metrics in Appendix~\ref{app:cross-domain-protocol}.

\begin{table*}[!t]
\centering
{\fontsize{7}{7.8}\selectfont
\setlength{\tabcolsep}{1.8pt}\renewcommand{\arraystretch}{1.0}
\def\ArrTableBody{
\toprule
\multirow{2}{*}{Domain} & \multicolumn{3}{c|}{D$^2$-MoE} & \multicolumn{3}{c|}{MoE-SVD} & \multicolumn{3}{c}{TD-MoE} \\
\cmidrule(lr{2pt}){2-4}\cmidrule(lr{2pt}){5-7}\cmidrule(lr{2pt}){8-10}
 & Unwhitened & Whitened & AdaWhiten & Unwhitened & Whitened & AdaWhiten & Unwhitened & Whitened & AdaWhiten \\
\midrule
Wiki & 1.2384 & 0.5778 & 0.5785 & 0.9179 & 0.7905 & 0.7572 & 1.6493 & 1.8094 & 1.6067 \\
OpenBookQA & 0.6452 & 0.5117 & 0.5193 & 0.8461 & 0.7752 & 0.7729 & 1.9854 & 2.1693 & 1.9781 \\
ARC-Easy & 0.4026 & 0.3455 & 0.3207 & 0.6938 & 0.7229 & 0.7693 & 0.8450 & 0.8416 & 0.8198 \\
WinoGrande & 0.2362 & 0.1499 & 0.1582 & 0.3051 & 0.3504 & 0.3284 & 0.6036 & 0.8044 & 0.5592 \\
ARC-Challenge & 1.2928 & 1.5676 & 1.3405 & 1.3682 & 1.3264 & 1.2762 & 1.3557 & 1.5730 & 1.3427 \\
PIQA & 1.1804 & 1.1740 & 1.0946 & 0.3801 & 0.3560 & 0.3328 & 0.4495 & 0.6625 & 0.4204 \\
MathQA & 0.9498 & 0.8037 & 0.7984 & 1.5030 & 1.4091 & 1.3678 & 1.4515 & 1.5722 & 1.4899 \\
HellaSwag & 2.3692 & 2.2512 & 2.1377 & 1.1129 & 1.2961 & 1.1122 & 1.6348 & 2.4365 & 1.6840 \\
MBPP & 1.0745 & 0.7130 & 0.6964 & 0.8703 & 0.8937 & 0.8769 & 1.8237 & 2.1250 & 1.9266 \\
\bottomrule
} % ArrTableBody
\setbox0=\hbox{\begin{tabular}{l|ccc|ccc|ccc}\ArrTableBody\end{tabular}}
\setlength{\tabcolsep}{\dimexpr\tabcolsep+(\linewidth-\wd0)/20\relax}
\begin{tabular}{l|ccc|ccc|ccc}\ArrTableBody\end{tabular}}
\caption{Teacher KL by evaluation domain on Qwen3 at 40\% compression (lower is better).}
\label{tab:cross-domain-detail}
\end{table*}

\subsection{Sensitivity to Selection Parameters}
\label{app:sensitivity-results}
\begin{figure*}[t]
\centering
\includegraphics[width=.94\textwidth]{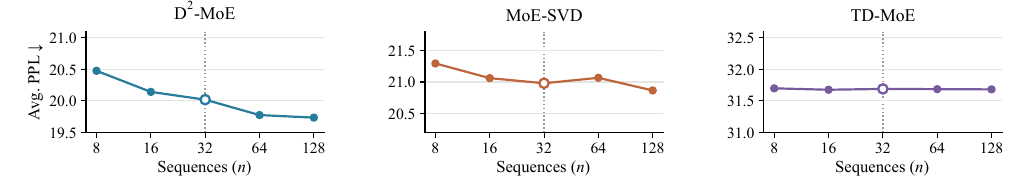}
\caption{Sensitivity of perplexity to the scoring budget $n$.}
\label{fig:scoring-budget}
\vspace{8pt}
\includegraphics[width=.94\textwidth]{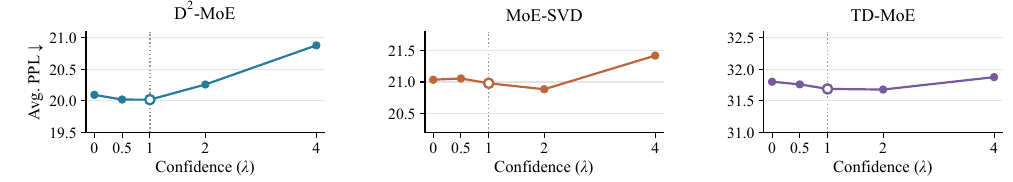}
\caption{Sensitivity of perplexity to the confidence coefficient $\lambda$.}
\label{fig:confidence-sensitivity}
\end{figure*}

\paragraph{Scoring budget.} Figure~\ref{fig:scoring-budget} shows how PPL varies with the scoring budget on Qwen3 at 40\% compression, with $\lambda=1$. We vary $n\in\{8,16,32,64,128\}$ using nested Wiki samples. Increasing the budget from 8 to 32 sequences reduces PPL for D$^2$-MoE and MoE-SVD. Beyond 32 sequences, additional gains are limited despite the increased computational cost. TD-MoE's PPL varies by less than 0.03 across the entire sweep, indicating low sensitivity to the scoring budget.

\paragraph{Confidence filtering.} Figure~\ref{fig:confidence-sensitivity} reports results for $\lambda\in\{0,0.5,1,2,4\}$ on Qwen3 at 40\% compression, with $n=32$. A larger $\lambda$ requires a greater predicted improvement relative to its standard error; at $\lambda=0$, the confidence filter requires only a positive mean predicted benefit. Performance remains relatively stable around $\lambda=1$ across all three methods.

\paragraph{Perturbation filtering.} Table~\ref{tab:q-sensitivity} reports results for $\rho\in\{0.90,0.95,0.99,1\}$ on Qwen2 at 60\% compression, with $n=32$ and $\lambda=1$. Compared with the uncapped setting ($\rho=1$), $\rho=0.95$ improves accuracy across all three methods. It also lowers PPL for D$^2$-MoE and MoE-SVD, while TD-MoE's PPL changes little. Tightening the cap further to $\rho=0.90$ worsens both metrics for D$^2$-MoE and MoE-SVD, whereas TD-MoE gains accuracy with a small increase in PPL.

\begin{table}[!htbp]
\centering
{\fontsize{7.5}{8.3}\selectfont
\setlength{\tabcolsep}{3.5pt}\renewcommand{\arraystretch}{1.0}
\def\ArrTableBody{
\toprule
\multirow{2}{*}{$\rho$} & \multicolumn{2}{c|}{D$^2$-MoE} & \multicolumn{2}{c|}{MoE-SVD} & \multicolumn{2}{c}{TD-MoE} \\
\cmidrule(lr{2pt}){2-3}\cmidrule(lr{2pt}){4-5}\cmidrule(lr{2pt}){6-7}
 & PPL $\downarrow$ & Acc. $\uparrow$ & PPL $\downarrow$ & Acc. $\uparrow$ & PPL $\downarrow$ & Acc. $\uparrow$ \\
\midrule
0.9 & 12.61 & 54.58 & 15.09 & 51.35 & 16.32 & 52.63 \\
0.95 & 12.56 & 55.03 & 15.03 & 51.71 & 16.31 & 52.50 \\
0.99 & 12.61 & 54.58 & 14.94 & 49.99 & 16.28 & 52.09 \\
1 & 12.61 & 54.53 & 15.90 & 50.08 & 16.28 & 52.02 \\
\bottomrule
} % ArrTableBody
\setbox0=\hbox{\begin{tabular}{c|cc|cc|cc}\ArrTableBody\end{tabular}}
\setlength{\tabcolsep}{\dimexpr\tabcolsep+(\linewidth-\wd0)/14\relax}
\begin{tabular}{c|cc|cc|cc}\ArrTableBody\end{tabular}}
\caption{Sensitivity to perturbation quantile $\rho$ on Qwen2 at 60\% compression, with $n=32$ and $\lambda=1$. PPL and Acc. denote Avg. PPL ($\downarrow$) and Avg. Acc. (\%, $\uparrow$); $\rho=1$ disables the perturbation cap.}
\label{tab:q-sensitivity}
\end{table}

\newpage
\subsection{Calibration Source}
\label{app:calibration-source}

Table~\ref{tab:calibration-source} compares Wiki and C4 scoring data on Qwen3 at 40\% compression, with the Wiki-constructed factors and selection parameters fixed. We recompute scoring statistics using 32 sequences of 256 tokens from each source. With either scoring source, \method{} improves both PPL and accuracy over both uniform baselines (Appendix~\ref{app:full-results}), indicating that the selection gains persist when factor construction and scoring use different corpora.

\begin{table}[!htbp]
\centering
{\fontsize{7.5}{8.3}\selectfont
\setlength{\tabcolsep}{2.5pt}\renewcommand{\arraystretch}{1.0}
\def\ArrTableBody{
\toprule
\multirow{2}{*}{Source} & \multicolumn{2}{c|}{D$^2$-MoE} & \multicolumn{2}{c|}{MoE-SVD} & \multicolumn{2}{c}{TD-MoE} \\
\cmidrule(lr{2pt}){2-3}\cmidrule(lr{2pt}){4-5}\cmidrule(lr{2pt}){6-7}
 & PPL $\downarrow$ & Acc. $\uparrow$ & PPL $\downarrow$ & Acc. $\uparrow$ & PPL $\downarrow$ & Acc. $\uparrow$ \\
\midrule
Wiki & 20.02 & 52.67 & 20.98 & 49.10 & 31.69 & 46.32 \\
C4 & 20.82 & 53.04 & 20.70 & 49.33 & 31.95 & 46.16 \\
\bottomrule
} % ArrTableBody
\setbox0=\hbox{\begin{tabular}{c|cc|cc|cc}\ArrTableBody\end{tabular}}
\setlength{\tabcolsep}{\dimexpr\tabcolsep+(\linewidth-\wd0)/14\relax}
\begin{tabular}{c|cc|cc|cc}\ArrTableBody\end{tabular}}
\caption{Effect of the scoring source on Qwen3 at 40\% compression. Candidate factors are fixed; each source supplies 32 sequences of 256 tokens. PPL and Acc. denote Avg. PPL and Avg. Acc. (\%).}
\label{tab:calibration-source}
\end{table}

\newpage
\subsection{Seed Stability}
\label{app:seed-stability}

Table~\ref{tab:seed-details} reports seed stability on Qwen3 at 40\% compression. We jointly vary the Wiki-sampling and Fisher-estimation seeds over $\{3,10,42\}$, keeping the scoring budget, candidate factors, and selection parameters fixed. Sample standard deviations range from 0.01 to 0.10 for PPL and from 0.13 to 0.17 percentage points for accuracy across the three methods. Every run outperforms both uniform baselines on both metrics, showing that the gains persist across seeds.

\begin{table}[!htbp]
\centering
{\fontsize{7.5}{8.3}\selectfont
\setlength{\tabcolsep}{2.5pt}\renewcommand{\arraystretch}{1.0}
\def\ArrTableBody{
\toprule
\multirow{2}{*}{Seed} & \multicolumn{2}{c|}{D$^2$-MoE} & \multicolumn{2}{c|}{MoE-SVD} & \multicolumn{2}{c}{TD-MoE} \\
\cmidrule(lr{2pt}){2-3}\cmidrule(lr{2pt}){4-5}\cmidrule(lr{2pt}){6-7}
 & PPL $\downarrow$ & Acc. $\uparrow$ & PPL $\downarrow$ & Acc. $\uparrow$ & PPL $\downarrow$ & Acc. $\uparrow$ \\
\midrule
3 & 20.02 & 52.67 & 20.98 & 49.10 & 31.69 & 46.32 \\
10 & 19.92 & 52.36 & 21.04 & 49.29 & 31.67 & 46.45 \\
42 & 20.11 & 52.61 & 21.15 & 49.40 & 31.67 & 46.18 \\
\midrule
\shortstack[l]{Mean\\($\pm$ SD)} & \shortstack{$20.02$\\$\pm0.10$} & \shortstack{$52.55$\\$\pm0.17$} & \shortstack{$21.06$\\$\pm0.08$} & \shortstack{$49.26$\\$\pm0.16$} & \shortstack{$31.68$\\$\pm0.01$} & \shortstack{$46.32$\\$\pm0.13$} \\
\bottomrule
} % ArrTableBody
\setbox0=\hbox{\begin{tabular}{l|cc|cc|cc}\ArrTableBody\end{tabular}}
\setlength{\tabcolsep}{\dimexpr\tabcolsep+(\linewidth-\wd0)/14\relax}
\begin{tabular}{l|cc|cc|cc}\ArrTableBody\end{tabular}}
\caption{Effect of random seeds on Qwen3 at 40\% compression, with candidate factors and selection parameters fixed. The summary reports the mean and sample standard deviation over three runs. PPL and Acc. denote Avg. PPL ($\downarrow$) and Avg. Acc. (\%, $\uparrow$).}
\label{tab:seed-details}\label{tab:seed-stability}
\end{table}

\FloatBarrier

\end{document}